%% file: main.tex
\documentclass[10pt]{article}

\pdftrailerid{}

\usepackage[letterpaper,textwidth=5.5in,textheight=9in,centering]{geometry}
\usepackage[T1]{fontenc}
\usepackage{mathptmx}
\usepackage[scaled=0.92]{helvet}
\IfFileExists{zi4.sty}{%
  \usepackage[scaled=0.95]{zi4}
  \makeatletter
  \input{t1zi4.fd}
  \makeatother
  \DeclareFontShape{T1}{zi4}{m}{it}{<->ssub*zi4/m/n}{}
  \DeclareFontShape{T1}{zi4}{m}{sl}{<->ssub*zi4/m/n}{}
  \DeclareFontShape{T1}{zi4}{b}{it}{<->ssub*zi4/b/n}{}
  \DeclareFontShape{T1}{zi4}{b}{sl}{<->ssub*zi4/b/n}{}
  \DeclareFontShape{T1}{zi4}{bx}{it}{<->ssub*zi4/bx/n}{}
  \DeclareFontShape{T1}{zi4}{bx}{sl}{<->ssub*zi4/bx/n}{}
}{%
  
}
\usepackage{microtype}
\usepackage{graphicx}
\usepackage{booktabs}
\usepackage{array}
\usepackage{tabularx}
\usepackage{xcolor}
\usepackage[font=small,labelfont=bf,labelsep=period,skip=5pt]{caption}
\usepackage{enumitem}
\usepackage{amsmath}
\usepackage{amssymb}
\usepackage{amsthm}
\usepackage{mathtools}
\usepackage{placeins}
\usepackage{flafter}
\usepackage{algorithm}
\usepackage{algorithmic}
\usepackage[numbers,sort&compress]{natbib}
\usepackage{hyperref}

\definecolor{linkblue}{HTML}{1D4ED8}
\definecolor{citeblue}{HTML}{1E40AF}
\definecolor{rulegray}{HTML}{475569}
\definecolor{rowhl}{HTML}{F1EDF9}
\newcommand{\hlrow}{\smash{\rlap{\color{rowhl}\rule[-2.5pt]{\textwidth}{9.4pt}}}}
\newcommand{\hlrows}{\smash{\rlap{\color{rowhl}\rule[-2.1pt]{\textwidth}{7.9pt}}}}
\newcommand{\subtabtitle}[2]{\par\noindent\makebox[\textwidth][l]{\footnotesize\textbf{#1}\ \textnormal{#2}}\par\vspace{0.5pt}}

\hypersetup{
  colorlinks=true,
  linkcolor=linkblue,
  citecolor=citeblue,
  urlcolor=linkblue,
  pdftitle={Post-Training Loops Work in Hybrid LLMs},
  pdfauthor={Binghui Xie, Yangkai Wei, Peiran Dong, Tianyi Zhang, Haoxiang Yang, Qixiong Jiang, Yifan Chang, Zexi Li, Kaiwen Zhou, Yinchuan Li}
}

\theoremstyle{plain}

\newtheorem{proposition}{Proposition}

\theoremstyle{definition}

\theoremstyle{remark}

\newcommand{\R}{\mathbb{R}}
\newcommand{\E}{\mathbb{E}}
\newcommand{\KL}{D_{\mathrm{KL}}}
\newcommand{\rms}{\mathrm{rms}}
\newcommand{\grms}{g_{\mathrm{rms}}}
\newcommand{\stoptag}{\texttt{</think>}}
\newcommand{\looparm}{\texttt{Loop2}}
\newcommand{\singlearm}{\texttt{Single}}
\newcommand{\forcedarm}{\texttt{Forced1}}
\newcommand{\nativearm}{\texttt{Base}}
\newcommand{\kvlast}{\texttt{kvlast}}
\newcommand{\kvfull}{\texttt{kvfull}}
\newcommand{\bypass}{\texttt{Core-Bypass}}
\newcommand{\inputgate}{\texttt{InputGate}}

\setlist{itemsep=2pt,parsep=0pt,topsep=3pt,partopsep=0pt,leftmargin=1.4em}
\setlist[enumerate]{leftmargin=1.6em}

\renewcommand{\arraystretch}{1.07}
\makeatletter
\renewcommand\section{\@startsection{section}{1}{\z@}%
  {-2.4ex \@plus -0.6ex \@minus -0.3ex}%
  {1.1ex \@plus 0.2ex}%
  {\normalfont\large\bfseries}}
\renewcommand\subsection{\@startsection{subsection}{2}{\z@}%
  {-1.9ex \@plus -0.5ex \@minus -0.2ex}%
  {0.8ex \@plus 0.2ex}%
  {\normalfont\normalsize\bfseries}}
\renewcommand\paragraph{\@startsection{paragraph}{4}{\z@}%
  {1.2ex \@plus 0.4ex \@minus 0.2ex}%
  {-0.7em}%
  {\normalfont\normalsize\bfseries}}

\renewcommand{\maketitle}{%
  \begingroup
  \centering
  {\color{rulegray}\rule{\textwidth}{1.6pt}}\par\vspace{0.6em}
  {\Large\bfseries\@title\par}
  \vspace{0.5em}{\color{rulegray}\rule{\textwidth}{0.5pt}}\par\vspace{0.85em}
  {\normalsize\@author\par}
  \vspace{0.75em}
  \endgroup}

\renewenvironment{abstract}{%
  \begin{center}\large\bfseries Abstract\end{center}\vspace{-0.9ex}%
  \list{}{\leftmargin=0.35in\rightmargin=0.35in}\item\relax}
  {\endlist\vspace{0.4em}}
\makeatother

\title{Post-Training Loops Work in Hybrid LLMs}

\author{%
  \begin{tabular}{@{}c@{}}
    Binghui Xie$^*$,\hspace{0.8em}%
    Yangkai Wei$^{*\dagger\ddagger}$,\hspace{0.8em}%
    Peiran Dong$^*$,\hspace{0.8em}%
    Tianyi Zhang,\hspace{0.8em}%
    Haoxiang Yang,\hspace{0.8em}%
    Qixiong Jiang,\\[3pt]
    Yifan Chang,\hspace{0.8em}%
    Zexi Li,\hspace{0.8em}%
    Kaiwen Zhou,\hspace{0.8em}%
    Yinchuan Li\\[6pt]
    \normalfont Knowin AI\\[4pt]
    {\normalfont\footnotesize\ifdefined\color\color[gray]{0.45}\fi%
      $^*$Equal contribution.\quad
      $^\dagger$Project lead.\quad
      $^\ddagger$Corresponding author.%
    }%
  \end{tabular}%
}
\date{}

\begin{document}
\maketitle

\input{abstract}
\input{sec1_intro}
\input{sec2_testbed_thresholds}
\input{sec3_capability}
\input{sec4_dissociation}
\input{sec5_payoffs}
\input{sec6_discussion}

\FloatBarrier
\bibliographystyle{linkedtitles}
\bibliography{references}

\clearpage
\appendix
\setcounter{topnumber}{3}
\setcounter{totalnumber}{4}
\counterwithin{table}{section}
\counterwithin{figure}{section}
\input{app_a_proofs_lit}
\input{app_b_to_f_audits}

\end{document}

%% file: abstract.tex
\begin{abstract}
Looped Transformers spend more compute per token by reusing layers.
Can a pretrained model learn to reason better by running its middle layers twice?
We show that \textbf{post-training alone is enough} on 9B and 27B hybrid models.
We train the shared middle layers, freeze the surrounding layers, and use a small gate to control what the first pass sends to the second.

On math and science problems where both runs use exactly 1,024 thinking tokens, looping beats matched single-pass models by \textbf{4.8 percentage points on 9B and 4.7 on 27B}.
With a 65K generation budget, our 27B model scores 88.3\% across math, science, and code, up from 86.0\% for the pretrained model, with \textbf{50\% fewer thinking tokens} on average.

On 9B, keeping separate recurrent states but sharing one attention cache preserves \textbf{91\% of the second-pass gain} at equal thinking length, with no retraining and no extra attention KV memory per token.
\end{abstract}

%% file: sec1_intro.tex
\begin{figure}[!htb]
\centering
\includegraphics[width=\textwidth]{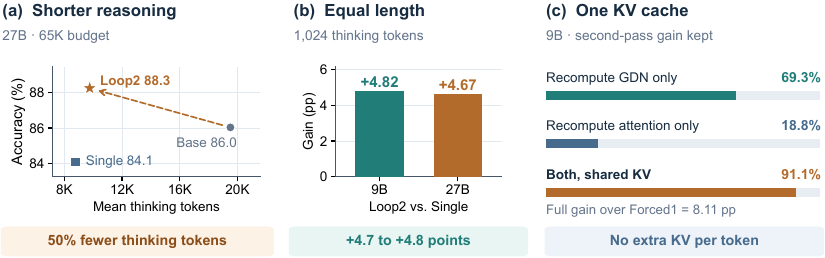}
\caption{\textbf{What does a second pass buy?}
\textbf{(a)} At 65K, looped 27B uses half as many thinking tokens as the pretrained model and scores higher.
\textbf{(b)} Both scales beat matched single-pass models when both runs use exactly 1,024 thinking tokens.
\textbf{(c)} On a separate 9B test at the same length, sharing the attention cache preserves 91\% of the gain over running the same weights once.}
\label{fig:overview}
\end{figure}

\section{Introduction}
\label{sec:intro}

A reasoning model can spend more compute by writing more tokens~\citep{wei2022cot,snell2024testtime,deepseek2025r1}.
A looped Transformer can also spend more compute \emph{on each token} by running the same layers twice~\citep{dehghani2019universal,geiping2025huginn,saunshi2025latent,zhu2025ouro}.
Can a model that learned to run each layer once benefit from a second pass?

Prior work on adding loops after pretraining reports mixed results.
Some studies find better accuracy or shorter reasoning chains~\citep{mcleish2025retrofitting,park2026loopus,shapiro2026retrofitting,marchenko2026closing,titus2026loopedqwen38}.
Others find no consistent accuracy gain over matched single-pass models~\citep{sukthanker2026nofreeloop,li2026loopadapter}.

\begin{samepage}\textbf{A model can score higher simply by stopping sooner.}
In an early test, our 9B base model scores 31.5\% with a 12K generation budget when unfinished answers count as wrong.
If we end thinking at 8K and reserve 4K for the answer, accuracy jumps to 69.2\% without changing a single weight (Table~\ref{tab:app_capforced}).
Does looping help when both models think for exactly the same number of tokens?\par\end{samepage}

\textbf{Yes, at both scales.}
We run the middle quarter of the layers twice in \texttt{Qwen3.5-9B} and \texttt{Qwen3.8-27B}~\citep{qwen35model2026,qwen2026hybrid}.
Each block learned to read the output of earlier layers. Feeding it its own output changes both the scale and the content of that input.
Our \inputgate{} starts the second pass from the original input and adds a small correction from the first pass.
We train only the shared block and the gate, using supervised fine-tuning followed by reinforcement learning with verifiable rewards.

On GPQA-Diamond, the looped 27B model gets 37 more answers right than its matched single-pass counterpart in 516 paired runs where both use exactly 1,024 thinking tokens.
Against the same weights run once, it gains 4.7 percentage points in a separate set of 553 equal-length pairs (Table~\ref{tab:app_strata}).

\textbf{What happens when we give the models more time?}
At 65K, looped 27B scores 88.26\%, ahead of the pretrained model (86.04\%) and the matched single-pass model (84.07\%).
On 9B, trained only with short windows, the result reverses.
A 6.85-point lead over the single-pass model at 8K becomes an 8.52-point deficit at 65K.

A clue comes from one token, \stoptag{}.
As a solution grows longer, the two runs of the 9B checkpoint agree more closely on ordinary tokens.
Yet the second pass increasingly favors ending the reasoning early.
On 27B, trained with both short and long windows, it favors continued reasoning on average.

\textbf{Which memory does the second pass need?}
In a hybrid Transformer, the attention cache grows with every token, while Gated DeltaNet (GDN) keeps a fixed-size recurrent state~\citep{yang2025gateddeltanet}.
On 9B, reusing first-pass attention outputs while recomputing GDN preserves 69\% of the equal-length gain from the second pass.
The reverse swap preserves just 19\%.
We test a cache policy also used in Koi-4B~\citep{ladhak2026koi}.
\textbf{Keep the recurrent states separate and share one attention cache.}
This preserves 91\% of the gain (Figure~\ref{fig:overview}c) and lets a fixed pool hold about 24\% more tokens than separate caches.
\FloatBarrier

%% file: sec2_testbed_thresholds.tex
\section{How to Train and Test a Loop}
\label{sec:testbed}

\begin{figure}[t]
\centering
\includegraphics[width=\textwidth]{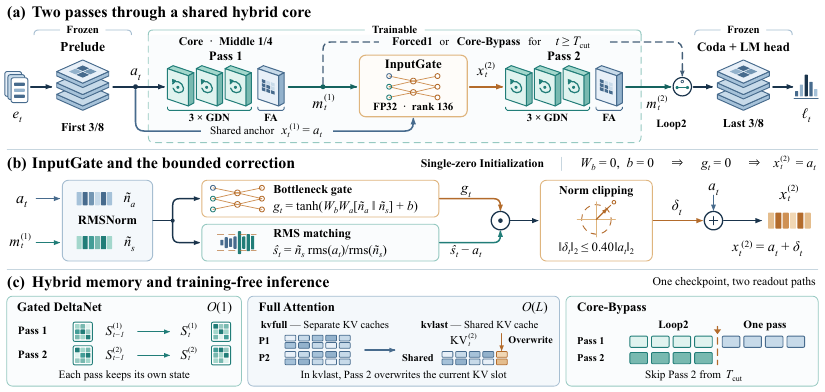}
\caption{\textbf{How the second pass works.}
\textbf{(a)}~Both passes use the same Core weights. The frozen Coda reads the output of either pass.
\textbf{(b)}~\inputgate{} adds a bounded correction to the original input. The correction starts at zero.
\textbf{(c)}~Each pass keeps its own recurrent state. At inference, we can share the attention cache (\kvlast{}) or switch to one pass mid-generation (\bypass{}).}
\label{fig:arch}
\end{figure}

\subsection{One Checkpoint, Two Ways to Run It}
\label{sec:testbed_arch}

For each token, we run the middle quarter of the model twice (Figure~\ref{fig:arch}a).
This shared block, the \textbf{Core}, spans 8 of 32 layers in \texttt{Qwen3.5-9B} and 16 of 64 in \texttt{Qwen3.8-27B}~\citep{qwen35model2026,qwen2026hybrid}.
The layers before it (the \textbf{Prelude}) and after it (the \textbf{Coda}) run once.
We train only the Core and a small gate, leaving the Prelude, Coda, and output head frozen.
We use only the language backbones. In both models, each block contains three Gated DeltaNet (GDN) layers and one full attention (FA) layer~\citep{yang2024deltanet,yang2025gateddeltanet}.
By default, each pass keeps its own recurrent states and attention KV cache.

\paragraph{What should the Core see on the second pass?}
On 27B, layer~24 learned to read the output of layer~23. Simply looping the Core would feed it the output of layer~39.
By then, both the scale and the content of the activations have changed.
\inputgate{} keeps the original input $a_t$ and lets the first pass propose a correction (Figure~\ref{fig:arch}b).
We rescale the first-pass output $m_t^{(1)}$ to match the root mean square (RMS) of $a_t$, giving $\hat{s}_t$. The second pass takes
\begin{equation}
\label{eq:gate_overview}
x_t^{(2)}=a_t+\delta_t,\qquad
\delta_t=\mathrm{clip}_{\eta}\!\left(g_t\odot(\hat{s}_t-a_t)\,;\,a_t\right),
\qquad \|\delta_t\|_2\leq 0.40\,\|a_t\|_2 .
\end{equation}
The gate $g_t$ weights each coordinate separately. If the correction exceeds the limit ($\eta=0.40$), we shrink it without changing its direction.

\textbf{The correction starts at zero.}
We normalize $a_t$ and $m_t^{(1)}$, concatenate them, and apply a rank-136 bottleneck and $\tanh$.
We set the output projection and bias to zero, following work on residual scaling and zero initialization~\citep{bachlechner2020rezero,touvron2021layerscale,diep2025zeroinit}.
This preserves the pretrained predictions when both passes start from identical states.
Random initial weights in the input projection let the output projection learn from the first update. The gate runs in FP32 and adds less than 0.02\% to either model's parameter count (Appendix~\ref{app:gate_spec}).

\paragraph{What does the second pass add?}
We call the pretrained model \nativearm{} and the model trained for one pass \singlearm{}.
The other two runs share one looped checkpoint.
\forcedarm{} sends the first-pass output $m_t^{(1)}$ straight to the Coda, skipping Pass~2.
\looparm{} runs both passes and sends $m_t^{(2)}$ to the Coda.
On a fixed set of examples, the accuracy gain splits into two terms.
\begin{equation}
\label{eq:four_arm}
\underbrace{\looparm{}-\singlearm{}}_{\Delta_{\mathrm{total}}}
\quad=\quad
\underbrace{\forcedarm{}-\singlearm{}}_{\Delta_{\mathrm{repr}}\ \text{(looped training)}}
\quad+\quad
\underbrace{\looparm{}-\forcedarm{}}_{\Delta_{\mathrm{infer}}\ \text{(running Pass 2)}} .
\end{equation}
We compute all differences before rounding.

\paragraph{Matched training.}
We use supervised fine-tuning (SFT), then reinforcement learning with verifiable rewards (RLVR)~\citep{shao2024deepseekmath,yu2025dapo}, with no length penalty.
Each pair shares the same trainable backbone layers, SFT data, RLVR prompts, rollout order, Core learning rate, and update count.
\mbox{\textbf{Short-window 9B}} trains for 40 RLVR steps with 1K, 2K, or 4K thinking caps. A 20-step continuation uses 2K, 4K, or 16K caps.
\mbox{\textbf{Mixed-horizon 27B}} trains for 20 steps. Each batch has 51 prompts with short caps and 13 with free generation up to 12K tokens (Table~\ref{tab:app_hparams}).

\subsection{Comparing Models at Equal Thinking Length}
\label{sec:stopping_illusion}

At 8K on GPQA-Diamond, our 27B looped model trails \singlearm{} by 3.16 points.
In 79 paired runs, only \singlearm{} finishes by the cutoff.
Given more time, \looparm{} solves 63 of those cases. By 65K, it leads by 3.28 points (Table~\ref{tab:app_gpqa_strata}).

\textbf{We budget thinking and answering separately.}
In our \emph{forced-answer} evaluation, we cap thinking at $B\in\{1{,}024, 2{,}048, 4{,}096\}$ tokens. We insert \stoptag{} if the model is still thinking. Every run gets up to 512 additional tokens to answer.
We draw four samples for each of 455 problems. The math set combines AIME 2025 and 2026, HMMT February 2025 and 2026, and MATH-500 Level~5~\citep{hendrycks2021math,lightman2023verify}. The science set is GPQA-Diamond~\citep{rein2023gpqa}.

\looseness=-1
Two runs with the same cap can still differ in length.
We report accuracy over all runs and separately compare paired runs in which both models use exactly $B$ thinking tokens ($E_{00}$).
The latter comparison rules out an advantage from stopping sooner on those pairs.
It does not equalize computation per token.

\subsection{Three Rules for Training a Loop}
\label{sec:thresholds}

\begin{figure}[!htb]
\centering
\includegraphics[width=\textwidth]{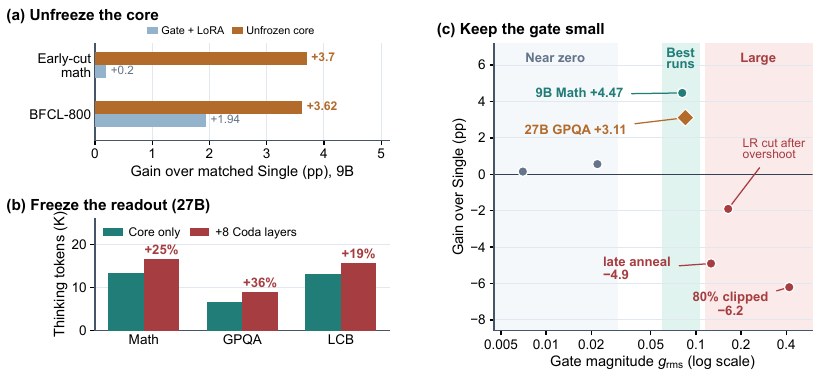}
\caption{\textbf{Three training choices.}
\textbf{(a)} Training the shared Core helps more than training adapters on 9B.
\textbf{(b)} Updating the readout lengthens 27B reasoning chains at 65K.
\textbf{(c)} Small gates work best in our sweep. Circles show 9B math and the diamond shows 27B GPQA.}
\label{fig:thresholds}
\end{figure}

\paragraph{1. Train the shared middle layers.}
Can a small adapter teach a frozen model to use a second pass?
We interrupt 9B mid-solution and allow 48 tokens for the answer (\texttt{direct48}).
On problems with integer answers, a gate plus LoRA~\citep{hu2021lora,li2026loopadapter} scores 46.6\%, almost tied with its single-pass counterpart at 46.4\%.
Training the 2.0B-parameter Core widens the gap to 50.8\% versus 47.1\% (Figure~\ref{fig:thresholds}a, Table~\ref{tab:thresholds}A).
We also test tool calling without thinking tokens on 800 multi-turn tasks from BFCL~\citep{patil2025bfcl}. The looped 9B model leads \singlearm{} by 3.62 points after SFT and 3.12 after RLVR (Appendix~\ref{app:bfcl}).

\paragraph{2. Freeze the readout layers.}
If training the Core helps, should we train more layers?
On 27B, we keep the loop over layers 24--39 and also train layers 40--47.
At 65K, the mean number of thinking tokens rises by 19--36\% across math, science and code.
Accuracy falls at all three generation budgets we test, by 9.38 points at 8K and 1.86 at 65K (Figure~\ref{fig:thresholds}b, Table~\ref{tab:thresholds}B).

\begin{table}[!htb]
\centering
\caption{\textbf{How training choices affect accuracy and length.}
Panels C and D use separate runs on the earlier math set (Appendix~\ref{app:stopping}). Gains are in percentage points.}
\label{tab:thresholds}
\footnotesize

\subtabtitle{(A) Which layers to train}{(9B)}
\begin{tabular*}{\textwidth}{@{\extracolsep{\fill}}llll@{}}
\toprule
Trainable part & Params & Integer math (\texttt{direct48}) & \texttt{BFCL-800} $\Delta$ vs.\ \singlearm{} (pp) \\
\midrule
Gate only (frozen backbone) & 3.81M (LoRA-matched) & 43.5 vs.\ 42.1 (\nativearm{}) & $+0.25$ \\
Gate $+$ in-layer LoRA & 3.96--23.9M & 46.6 vs.\ 46.4 (\singlearm{}) & $+1.94$ \\
\hlrow Unfrozen shared core & 2.0B & \textbf{50.8} vs.\ 47.1 (\singlearm{}) & $\mathbf{+3.62}$ (SFT), $\mathbf{+3.12}$ (RLVR) \\
\bottomrule
\end{tabular*}

\vspace{4pt}
\subtabtitle{(B) Training the readout}{(27B, loop over layers 24--39)}
\begin{tabular*}{\textwidth}{@{\extracolsep{\fill}}lrrrrrrrr@{}}
\toprule
 & \multicolumn{2}{c}{Forced-answer} & \multicolumn{3}{c}{Open-generation} & \multicolumn{3}{c}{Mean CoT at 65K} \\
\cmidrule(lr){2-3}\cmidrule(lr){4-6}\cmidrule(l){7-9}
Trainable layers & Math & Ans. limit & 8K & 32K & 65K & Math & GPQA & LCB \\
\midrule
\hlrow Core only (\texttt{L24-39}) & \textbf{63.85} & 31.61 & \textbf{59.12} & \textbf{82.26} & \textbf{88.26} & 13,362 & 6,732 & 13,302 \\
$+$8 Coda layers (\texttt{L24-47}) & 61.02 & 64.01 & 49.75 & 78.83 & 86.39 & 16,670 & 9,130 & 15,772 \\
\addlinespace[2pt]
Difference & $-2.82$ & $+32.39$ & $-9.38$ & $-3.43$ & $-1.86$ & $+25\%$ & $+36\%$ & $+19\%$ \\
\bottomrule
\end{tabular*}
\par{\scriptsize Forced-answer scores pool 1K--4K on math. Ans. limit gives the share of runs hitting the answer cap.}
\vspace{4pt}
\subtabtitle{(C) Gate magnitude}{(9B, Math, forced-answer)}
\begin{tabular*}{\textwidth}{@{\extracolsep{\fill}}llrrr@{}}
\toprule
Gate schedule & Gate LR & Gate $\grms$ & Clipped (\%) & $\Delta$ vs.\ \singlearm{} (pp) \\
\midrule
Fixed at SFT values & 0 during RLVR & 0.007--0.022 & 0.00 & $+0.15$ to $+0.56$ \\
\hlrow Two-stage LR drop (ours) & $1.5{\times}10^{-3} \to 10^{-4}$ & 0.081--0.086 & 0.00 & $\mathbf{+2.92}$ to $\mathbf{+4.47}$ \\
Late annealing & $1.5{\times}10^{-3}$ for 15 steps & 0.126 & 0.39 & $-4.9$ \\
No annealing & constant $1.5{\times}10^{-3}$ & 0.072 $\to$ 0.419 & 80.0 & $-6.2$ \\
LR drop after overshoot & $10^{-4}$ from step 20 & 0.164 & 2.70 & $-1.9$ \\
\bottomrule
\end{tabular*}

\vspace{4pt}
\subtabtitle{(D) Number of passes}{(9B, Math, forced-answer)}
\begin{tabular*}{\textwidth}{@{\extracolsep{\fill}}lrrrrl@{}}
\toprule
Passes & Effective layers & Gate $\grms$ & Clipped (\%) & Math accuracy & $\Delta$ \\
\midrule
$T{=}1$ & 32 & --- & --- & 51.59 & ref. \\
\hlrow $T{=}2$ & 40 & 0.086 & 0.00 & \textbf{54.51} & $+2.92$ vs.\ $T{=}1$ \\
$T{=}3$ & 48 & --- & 1.95 & 53.52 & $-0.99$ vs.\ $T{=}2$ \\
\bottomrule
\end{tabular*}
\end{table}

\paragraph{3. Keep the correction small.}
We track the RMS magnitude of the gate, \mbox{$\grms=\sqrt{\E[\|g_t\|_2^2/d]}$}.
On the earlier 9B math set, freezing the gate after SFT gains at most 0.56 points over \singlearm{}.
With a constant high learning rate, $\grms$ reaches 0.419, 80\% of corrections hit the clipping limit, and accuracy falls 6.2 points below \singlearm{}.
Our best runs fall between these extremes. At \mbox{$\grms=0.081$--$0.086$}, the gain is 2.92--4.47 points and no corrections are clipped (Figure~\ref{fig:thresholds}c, Table~\ref{tab:thresholds}C).

We lower the gate learning rate to $10^{-4}$ after ten RLVR steps on 9B and eight on 27B.
The two gates settle at similar magnitudes during training, 0.081 and 0.085 (Table~\ref{tab:app_hparams}).

\textbf{Does a third pass help?}
On 9B, a second pass raises Math accuracy from 51.59\% to 54.51\%. A third brings it back down to 53.52\% (Table~\ref{tab:thresholds}D).
We therefore use two passes by default.

%% file: sec3_capability.tex
\section{When Looping Helps and When It Hurts}
\label{sec:capability}

\subsection{More Correct Answers at the Same Thinking Length}
\label{sec:cap_tight}

\textbf{At exactly 1,024 thinking tokens, both models gain nearly five points.}
On 9B, \looparm{} gets 80 more answers right than \singlearm{} in 1,659 pairs where both use the full thinking budget.
On 27B, it gets 54 more right in 1,157 such pairs.
The gains are 4.82 and 4.67 percentage points, respectively (Table~\ref{tab:app_strata}).

\begin{table}[!htb]
\centering
\caption{\textbf{Accuracy (\%) with a fixed thinking cap.}
We include early stops and allow up to 512 additional tokens to answer. The last two columns pool the three caps.}
\label{tab:tight}
\footnotesize
\begin{tabular*}{\textwidth}{@{\extracolsep{\fill}}llrrrrr@{}}
\toprule
 & & \multicolumn{3}{c}{1K cap} & \multicolumn{2}{c}{1K, 2K and 4K pooled} \\
\cmidrule(lr){3-5}\cmidrule(l){6-7}
Model & Run & Math & GPQA & Overall & Math & GPQA \\
\midrule
9B & \singlearm{} & 28.02 & 52.15 & 38.52 & 40.89 & 61.87 \\
 & \forcedarm{} & 24.71 & 50.76 & 36.04 & 39.66 & 60.65 \\
\hlrow & \looparm{} & \textbf{31.71} & \textbf{58.08} & \textbf{43.19} & \textbf{43.84} & \textbf{64.35} \\
\midrule
27B & \singlearm{} & 49.61 & 61.87 & 54.95 & 61.74 & 70.41 \\
 & \forcedarm{} & 49.61 & 63.76 & 55.77 & 62.35 & 71.46 \\
\hlrow & \looparm{} & \textbf{51.85} & \textbf{66.92} & \textbf{58.41} & \textbf{63.85} & \textbf{73.53} \\
 & \looparm{} $+$ \kvlast{} & 50.88 & \textbf{66.92} & 57.86 & 63.00 & 73.32 \\
\bottomrule
\end{tabular*}
\end{table}

\begin{samepage}Including early stops at the 1K cap, \looparm{} still leads \singlearm{} by 4.67 points on 9B and 3.46 on 27B (Table~\ref{tab:tight}).
Switching off the second pass costs 7.14 and 2.64 points, respectively.
The 27B checkpoint retains a small lead over \singlearm{} when run once. The 9B checkpoint falls behind.\par\end{samepage}

\begin{figure}[!htb]
\centering
\includegraphics[width=\textwidth]{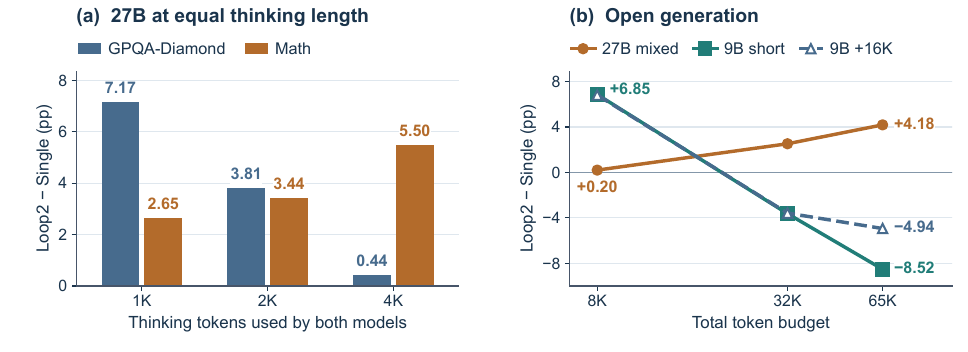}
\caption{\textbf{How does the gain over \singlearm{} change with budget?}
\textbf{(a)} Both runs use the full thinking cap. On 27B the gap widens on math and narrows on GPQA.
\textbf{(b)} With free generation, the budget covers thinking and answering together. Short-window 9B loses its lead as the budget grows.}
\label{fig:capability}
\end{figure}

\begin{samepage}On 27B GPQA, the equal-length gain over \singlearm{} narrows from 7.17 points at 1K to 0.44 at 4K.
On math it grows from 2.65 to 5.50 points (Figure~\ref{fig:capability}a).
On 9B, the combined equal-length gap falls to $-0.20$ points at 4K.
Fewer pairs reach the longer caps, so the problems also change.\par\end{samepage}

\subsection{What Survives When We Switch Off the Second Pass?}
\label{sec:cap_27b}

We now give each model one budget for the entire response. Unfinished answers count as wrong.
We keep the four math contests and GPQA-Diamond, and replace MATH-500 Level~5 with 175 problems from LiveCodeBench-v6 (LCB)~\citep{jain2024livecodebench}.
Each of the 496 problems has equal weight. We use four samples per math or science problem and one per coding problem.

\begin{table}[!htb]
\centering
\caption{\textbf{27B under open generation.}
Accuracy (\%) at three budgets and mean thinking tokens per sample at 65K. The shared-cache run keeps separate recurrent states.}
\label{tab:open}
\footnotesize
\begin{tabular*}{\textwidth}{@{\extracolsep{\fill}}lrrrrrrr@{}}
\toprule
 & \multicolumn{3}{c}{Overall accuracy} & \multicolumn{3}{c}{Accuracy at 65K} & Thinking \\
\cmidrule(lr){2-4}\cmidrule(lr){5-7}
Run & 8K & 32K & 65K & Math & GPQA & LCB & tokens \\
\midrule
\nativearm{} & 39.26 & 70.87 & 86.04 & 91.06 & \textbf{87.75} & 80.57 & 19,508 \\
\singlearm{} & 58.92 & 79.74 & 84.07 & 90.45 & 83.21 & 80.57 & 8,772 \\
\forcedarm{} & 57.46 & 81.05 & 86.29 & \textbf{92.28} & 87.12 & 81.14 & 9,836 \\
\hlrow\looparm{} & 59.12 & \textbf{82.26} & \textbf{88.26} & 91.46 & 86.49 & \textbf{88.00} & 9,756 \\
\looparm{} $+$ \kvlast{} & \textbf{59.17} & 81.96 & 87.30 & 91.46 & 86.62 & 85.14 & 9,692 \\
\bottomrule
\end{tabular*}
\end{table}

\textbf{Both post-trained models write shorter solutions.}
At 65K, \looparm{} uses 50\% fewer thinking tokens than the base model while raising accuracy from 86.04\% to 88.26\%.
On the 1,220 pairs where both answer correctly, mean thinking length falls from 14,316 to 6,855 tokens.
\singlearm{} writes even less on average but scores 84.07\% (Table~\ref{tab:open}).

\textbf{Code accounts for most of the lead.}
At 8K, \looparm{} and \singlearm{} are only 0.20 points apart.
At 65K, the gap reaches 4.18 points, of which 2.62 come from code.
On problems labeled Hard by LiveCodeBench, accuracy rises from 63.75\% to 76.25\% (Table~\ref{tab:app_lcb_split}).
On the full suite, the same looped weights run once score 86.29\%.
Running the second pass adds 1.97 points, with a 95\% interval of $[-0.05,4.03]$ (Table~\ref{tab:app_ci}).

\begin{table}[!htb]
\centering
\caption{\textbf{Train with a loop, then run once or twice.}
At 65K we average eight samples per coding problem. Math and science stay fixed. Pass~2 is \looparm{} minus \forcedarm{}.}
\label{tab:transfer}
\footnotesize
\begin{tabular*}{\textwidth}{@{\extracolsep{\fill}}lrrrrr@{}}
\toprule
27B accuracy (\%) & \singlearm{} & \forcedarm{} & \looparm{} & \looparm{} $+$ \kvlast{} & Pass 2 (pp) \\
\midrule
Contest math & 90.45 & \textbf{92.28} & 91.46 & 91.46 & $-0.81$ \\
GPQA-Diamond & 83.21 & \textbf{87.12} & 86.49 & 86.62 & $-0.63$ \\
LiveCodeBench & 81.93 & 83.50 & 85.00 & \textbf{85.07} & $+1.50$ \\
\midrule
\hlrow Overall & 84.55 & 87.12 & 87.20 & \textbf{87.27} & $+0.08$ \\
\bottomrule
\end{tabular*}
\end{table}

\textbf{How sensitive is the result to sampling?}
Averaging eight draws per coding problem reduces the lead on code from 7.43 to 3.07 points and the overall lead from 4.18 to 2.65 points.
On code, 1.57 points remain when we run the looped checkpoint once. The second pass adds 1.50 points on average.
On math and science the same checkpoint scores slightly higher with Pass~2 off (Table~\ref{tab:transfer}).
These draws vary the generation seed and hold training fixed (Table~\ref{tab:app_lcb_k8}).

\subsection{Why Does 9B Lose Its Lead?}
\label{sec:cap_9b_reversal}

\textbf{Both 9B models improve with more tokens. \singlearm{} improves faster.}
On the same open-generation tasks, short-window \looparm{} leads by 6.85 points at 8K and trails by 8.52 at 65K (Figure~\ref{fig:capability}b).
At 65K it falls behind in all three domains.

\begin{table}[!htb]
\centering
\caption{\textbf{9B under open generation.}
Longer training windows narrow the 65K gap. The two checkpoints in the last block received 20 additional RLVR updates.}
\label{tab:open_9b}
\footnotesize
\begin{tabular*}{\textwidth}{@{\extracolsep{\fill}}llrrrrrr@{}}
\toprule
 & & \multicolumn{3}{c}{Overall accuracy (\%)} & \multicolumn{3}{c}{Accuracy at 65K (\%)} \\
\cmidrule(lr){3-5}\cmidrule(l){6-8}
Training & Run & 8K & 32K & 65K & Math & GPQA & LCB \\
\midrule
Pretrained & \nativearm{} & 17.34 & 56.80 & 72.98 & 77.03 & 80.43 & 61.71 \\
\midrule
Short windows & \singlearm{} & 33.42 & 66.08 & 73.24 & 76.02 & 79.67 & 64.00 \\
 & \forcedarm{} & 33.47 & \textbf{66.43} & \textbf{73.44} & 76.42 & 79.92 & 64.00 \\
\hlrow & \looparm{} & \textbf{40.27} & 62.45 & 64.72 & 60.57 & 77.02 & 53.71 \\
\midrule
16K continuation & \singlearm{} & 34.68 & \textbf{68.40} & \textbf{72.63} & 74.59 & 79.04 & 64.00 \\
\hlrow & \looparm{} & \textbf{41.48} & 64.82 & 67.69 & 59.15 & 79.80 & 60.00 \\
\bottomrule
\end{tabular*}
\end{table}

Continuing training with windows up to 16K reduces the 65K deficit to 4.94 points while retaining a 6.80-point lead at 8K (Table~\ref{tab:open_9b}).
\begin{samepage}On the short-window checkpoint, switching off Pass~2 raises accuracy from 64.72\% to 73.44\% at 65K, but costs 6.80 points at 8K.
What makes the same computation useful early and costly later?\par\end{samepage}
\FloatBarrier

%% file: sec4_dissociation.tex
\section{What Changes on the Second Pass?}
\label{sec:dissociation}

\textbf{As solutions grow longer, \looparm{} and \forcedarm{} agree more closely on ordinary tokens.}
On short-window 9B, they diverge on when to stop.
The second pass increasingly favors \stoptag{}, the token that ends thinking.
The GDN layers affect both stopping and accuracy at equal thinking length.

\begin{figure}[t]
\centering
\includegraphics[width=\textwidth]{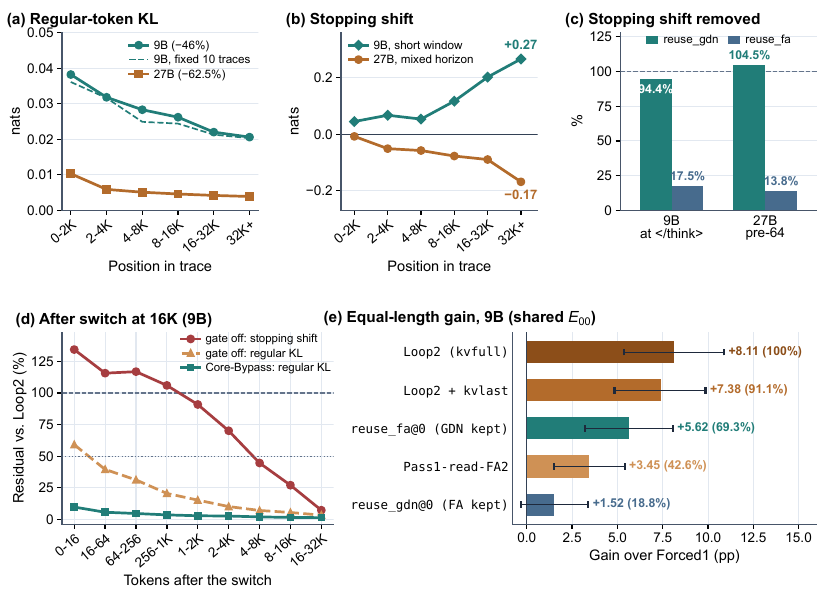}
\caption{\textbf{Which memory matters for the second pass?}
\textbf{(a)}~On matched prefixes, ordinary-token predictions grow closer. The dashed line follows ten fixed 9B traces.
\textbf{(b)}~Pass~2 favors stopping on short-window 9B and continuing on mixed-horizon 27B.
\textbf{(c)}~Replacing second-pass GDN outputs nearly removes the stopping shift near the end of thinking.
\textbf{(d)}~On 9B, the shift persists after we turn off the gate at 16K. \bypass{} skips Pass~2 altogether.
\textbf{(e)}~Accuracy gains over \forcedarm{} when all six 9B variants use exactly 1,024 thinking tokens. Bars show 95\% intervals (Table~\ref{tab:app_9b_decouple}).}
\label{fig:dissociation}
\end{figure}

\subsection{What to Write and When to Stop}
\label{sec:dissoc_profile}

We replay 36 long solutions from short-window 9B and 60 from mixed-horizon 27B.
At each position, \looparm{} and \forcedarm{} see the same prefix (teacher forcing).
We compare their next-token distributions, $p_{\mathrm{L2}}$ and $p_{\mathrm{F1}}$, to isolate the effect of the second pass on the next prediction (Figure~\ref{fig:dissociation}a--b, Appendix~\ref{app:dynamics}).

On ordinary tokens, the KL divergence $\KL(p_{\mathrm{L2}}\parallel p_{\mathrm{F1}})$ falls by 46\% on 9B and 62.5\% on 27B from the first 2K tokens to positions beyond 32K.
The decline on 9B also holds when we follow the same ten solutions that reach 32K.

We define the \emph{stopping shift} as $\log[p_{\mathrm{L2}}(\stoptag{})/p_{\mathrm{F1}}(\stoptag{})]$.
Positive values mean that the second pass makes the model more likely to end thinking at that position.
On 9B, the mean shift grows nearly sixfold, from $+0.045$ nats in the first 2K tokens to $+0.266$ beyond 32K.
On mixed-horizon 27B, the mean shift is negative in every position range, reaching $-0.169$ nats beyond 32K (Table~\ref{tab:app_27b_mainline_dissoc}).
On a shared subset of 30 traces, the mean stopping shift is $+0.099$ nats for short-window 27B and $-0.051$ for mixed-horizon 27B (Appendix~\ref{app:dynamics}).

\subsection{How Recurrent Memory Shapes Stopping and Accuracy}
\label{sec:dissoc_surgery}

Which part of the Core changes the decision to stop?
We replace the second-pass output of either Gated DeltaNet (GDN) or full attention (FA) with its first-pass output.
We call these swaps \texttt{reuse\_gdn} and \texttt{reuse\_fa}. The other component still runs twice (Figure~\ref{fig:dissociation}c, Table~\ref{tab:dissociation}A).

\begin{table}[t]
\centering
\caption{\textbf{What happens when we reuse first-pass outputs?}
\textbf{(A)}~Stopping shifts on fixed prefixes.
\textbf{(B)}~Free generation with matched \looparm{} reruns. The 122 long traces cover 90 equally weighted problems.
\textbf{(C)}~Shares use the \looparm{} gain over \forcedarm{} on the indicated set. The head-to-head comparisons use separate pairwise subsets (Table~\ref{tab:app_9b_decouple}).
We report accuracy in percent and differences in percentage points. The suffix \texttt{@}$t$ marks when reuse begins.}
\label{tab:dissociation}
\footnotesize
\subtabtitle{(A) Stopping shift on identical prefixes}{(nats). On 9B we use 24 traces only \forcedarm{} solved.}
\begin{tabular*}{\textwidth}{@{\extracolsep{\fill}}lrrrrr@{}}
\toprule
 & & \multicolumn{2}{c}{Shift after replacement} & \multicolumn{2}{c}{Share of shift removed} \\
\cmidrule(lr){3-4}\cmidrule(l){5-6}
Model, positions & \looparm{} shift & \texttt{reuse\_gdn} & \texttt{reuse\_fa} & \texttt{reuse\_gdn} & \texttt{reuse\_fa} \\
\midrule
9B, at \stoptag{} & $+0.1167$ & $+0.0066$ & $+0.0962$ & \textbf{94.4\%} & 17.5\% \\
27B, pre-64 (signed) & $-0.1070$ & $+0.0048$ & $-0.0922$ & \textbf{104.5\%} & 13.8\% \\
\bottomrule
\end{tabular*}

\vspace{5.5pt}
\subtabtitle{(B) Reusing first-pass GDN outputs during generation}{(short-window 9B)}
{\setlength{\tabcolsep}{3pt}
\begin{tabular*}{\textwidth}{@{\extracolsep{\fill}}lllrl@{}}
\toprule
Intervention & Cohort and budget & \looparm{} $\to$ intervened & $\Delta$ & Notes \\
\midrule
\texttt{reuse\_gdn@0} & Earlier suite, 8K & 51.50 $\to$ 40.92 & $-10.58$ & Math $-24.23$, unfin.\ 44$\to$57\% \\
\texttt{reuse\_gdn@0} & 122 long traces, 65K & 56.85 $\to$ 72.59 & $+15.74$ & Math $+19.93$, $+4{,}449$ tok \\
\texttt{reuse\_gdn@8192} & 122 long traces, 65K & 56.85 $\to$ 64.07 & $+7.22$ & applied after 8K \\
\bottomrule
\end{tabular*}}

\vspace{5.5pt}
\subtabtitle{(C) Six ways to run one checkpoint}{(short-window 9B, 1K forced-answer)}
\begin{tabular*}{\textwidth}{@{\extracolsep{\fill}}lrrrlrl@{}}
\toprule
 & \multicolumn{4}{c}{All pairs} & \multicolumn{2}{c}{Shared $E_{00}$} \\
\cmidrule(lr){2-5}\cmidrule(l){6-7}
Arm & All & Math & GPQA & $\Delta$ (share) & Acc. & $\Delta$ (share) \\
\midrule
\forcedarm{} & 41.77 & 32.86 & 50.51 & ref. & 33.55 & ref. \\
\hlrow\looparm{} (\kvfull{}) & \textbf{49.94} & \textbf{43.94} & 55.81 & $+8.16$ (100\%) & \textbf{41.65} & $+8.11$ (100\%) \\
\looparm{} $+$ \kvlast{} & 49.11 & 40.85 & \textbf{57.20} & $+7.33$ (89.8\%) & 40.93 & $+7.38$ (91.1\%) \\
\texttt{reuse\_fa@0} (GDN kept) & 48.09 & 40.85 & 55.18 & $+6.31$ (77.3\%) & 39.17 & $+5.62$ (69.3\%) \\
\texttt{Pass1-read-FA2} & 44.64 & 36.34 & 52.78 & $+2.87$ (35.2\%) & 37.00 & $+3.45$ (42.6\%) \\
\texttt{reuse\_gdn@0} (FA kept) & 43.69 & 36.34 & 50.88 & $+1.91$ (23.4\%) & 35.07 & $+1.52$ (18.8\%) \\
\midrule
\multicolumn{7}{@{}l}{Pairwise comparisons on $E_{00}$} \\
\multicolumn{7}{@{}l}{\quad\texttt{reuse\_fa@0} $-$ \texttt{reuse\_gdn@0} $= +4.60$ \qquad \texttt{Pass1-read-FA2} $-$ \kvlast{} $= -4.36$} \\
\bottomrule
\end{tabular*}
\end{table}

\textbf{Replacing GDN outputs nearly eliminates the shift.}
On the 24 traces where only \forcedarm{} was correct, the GDN swap removes 94.4\% of the stopping shift at \stoptag{}. The attention swap removes 17.5\%.
On 27B, the final stop is already nearly certain, so we measure the preceding 64 tokens.
The GDN swap moves the shift from $-0.1070$ to $+0.0048$ nats. This small sign reversal explains the 104.5\% in Figure~\ref{fig:dissociation}c. The attention swap removes 13.8\%.

\paragraph{How long does the signal last?}
At token 16,384 on 9B, we turn off \inputgate{} ($\delta_t=0$) but keep both passes running.
Over tokens 256--1,024 after the switch, ordinary-token KL is 79.5\% lower than with the gate on. The stopping shift is still 106\% of its value with the gate on.
Even 4K--8K tokens later, 44.6\% remains (Figure~\ref{fig:dissociation}d, Table~\ref{tab:app_relax}).

\begin{samepage}
\textbf{Turning off the gate makes the inputs identical. The recurrent states can still differ.}
The GDN update shows how that difference can persist.
On pass $p$, each head updates its state $S_t^{(p)}$ using key $k_t^{(p)}$ and value $v_t^{(p)}$~\citep{yang2025gateddeltanet}.
\begin{equation}
\label{eq:gdn_recurrence}
S_t^{(p)} = \alpha_t^{(p)} S_{t-1}^{(p)}\!\left(I - \beta_t^{(p)} k_t^{(p)} k_t^{(p)\top}\right) + \beta_t^{(p)} v_t^{(p)} k_t^{(p)\top}.
\end{equation}
The decay gate $\alpha_t$ controls how much of the previous state carries forward. The write gate $\beta_t$ controls how strongly the head updates the value associated with the current key.
Across the three checkpoints we probe, 16--19\% of Core GDN heads have mean retention $\bar{\alpha}>0.9995$.
Considering decay alone, these slow heads have estimated half-lives of roughly 4,000 tokens (Table~\ref{tab:app_gdn_alpha}, Appendix~\ref{app:rlvr_proof}).
\par\end{samepage}
We also compare the attention projections learned by \looparm{} and \singlearm{}. At both scales, the weights that control $\beta_t$ show the largest relative difference (Appendix~\ref{app:dynamics}).

\paragraph{When does earlier stopping help?}
We let short-window 9B generate freely and reuse first-pass GDN outputs from the first token (\texttt{reuse\_gdn@0}).
In an earlier 8K evaluation with one sample per problem on 567 problems, the share of unfinished runs rises from 44\% to 57\% and accuracy falls by 10.58 percentage points.
On a subset of 122 long traces at 65K, the same swap lets the model think for 4,449 more tokens on average and raises accuracy by 15.74 points (Table~\ref{tab:dissociation}B).

\paragraph{What if we hold thinking length fixed?}
We run the 9B checkpoint six ways on the earlier 392-problem set (Table~\ref{tab:app_9b_decouple}).
In 1,246 cases, all six use exactly 1,024 thinking tokens (shared $E_{00}$).
Here \looparm{} gains 8.11 points over \forcedarm{}.
Recomputing only GDN on the second pass preserves \textbf{69.3\%} of this gain. Recomputing only attention preserves \textbf{18.8\%} (Figure~\ref{fig:dissociation}e, Table~\ref{tab:dissociation}C).

\subsection{Why Two Passes Can Share One Attention Cache}
\label{sec:dissoc_law}

\textbf{The memory that matters most is cheap to keep.}
Separate GDN states cost the same at 1K and 65K. The attention cache grows with every token. Separate caches for the middle quarter of the model (\kvfull{}) add 25\% to the KV memory per token.

\paragraph{Run attention twice. Keep one KV cache.}
With \kvlast{}, Pass~2 overwrites the keys and values that Pass~1 just wrote. The GDN states stay separate.
On the same 1,246 cases, this preserves 7.38 of the 8.11 points gained by \looparm{} (91.1\%).
Can the cached history alone explain this gain?
When Pass~1 reads the history from Pass~2 but sends its own output to the Coda (\texttt{Pass1-read-FA2}), it retains only 42.6\% (Table~\ref{tab:dissociation}C).

\paragraph{Why does sharing change so little?}
In single-chunk prefill, Pass~1 reads the whole prompt before Pass~2 overwrites anything. The outputs match \kvfull{} exactly under identical arithmetic.
During decoding, Pass~1 reads earlier keys and values from Pass~2. With a small gate, this changes the first-pass output by $O(\grms)$.
The original input $a_t$ stays fixed, so the change reaches Pass~2 only through \inputgate{}, which scales it down again.

The resulting change in logits is \textbf{second order}, $O(\grms^2)$ (Proposition~\ref{prop:kvlast}, Appendix~\ref{app:kvlast_proof}).
The bound assumes identical prefixes, a fixed decoding horizon and a small, unclipped gate with low sensitivity to the first-pass output.
The measured RMS difference between \kvlast{} and \kvfull{} logits is \mbox{0.013--0.028}.

%% file: sec5_payoffs.tex
\section{Running Loops at Inference}
\label{sec:payoffs}

The two passes can share an attention cache from the start.
We can also switch back to one pass partway through a long solution.
Both changes work without retraining.

\begin{figure}[!htb]
\centering
\includegraphics[width=\textwidth]{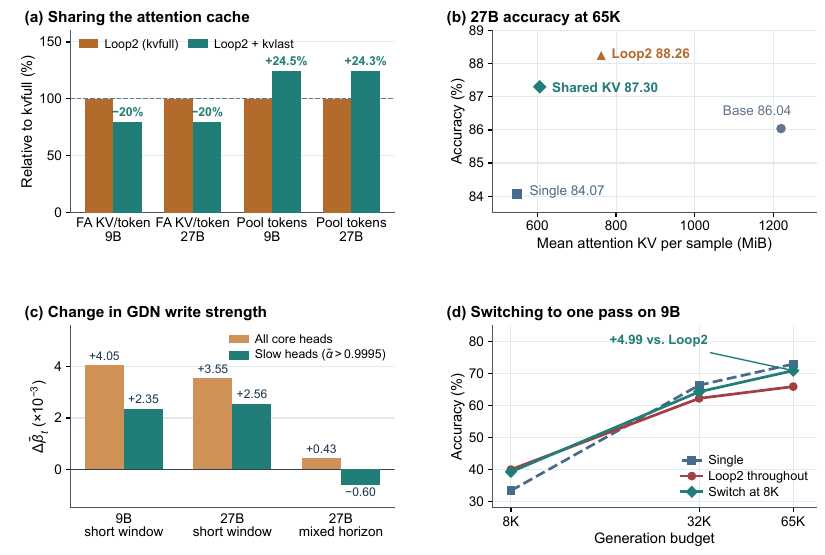}
\caption{\textbf{Two ways to reduce the cost of a second pass.}
\textbf{(a)} Sharing cuts attention KV memory per token by 20\% and increases token capacity in the same pool.
\textbf{(b)} Mean attention KV for thinking tokens at 65K.
\textbf{(c)} On 27B, mixed training windows reduce the change in GDN write strength between passes.
\textbf{(d)} Switching to one pass at 8K helps short-window 9B at longer budgets.}
\label{fig:payoffs}
\end{figure}

\subsection{Two Passes, One Attention Cache}
\label{sec:payoff_kvlast}

\textbf{How much memory does sharing save?}
With separate caches, each token uses $1.25\times$ the attention KV memory of a single pass.
Sharing brings this back to $1.00\times$ while leaving the GDN states separate.
In vLLM the same pool holds 24.5\% more tokens on 9B and 24.3\% more on 27B (Figure~\ref{fig:payoffs}a).
At 65K this raises estimated capacity from 28 to our cap of 32 concurrent requests on 9B, and from 6 to 7 on 27B (Table~\ref{tab:app_ledger}).

With shared KV, 27B stores as many bytes per token as the base model. Its shorter reasoning chains use 606~MiB on average at 65K, down from 1,219~MiB (Figure~\ref{fig:payoffs}b).

\paragraph{How much accuracy does sharing cost?}
On 27B, accuracy changes from 88.26\% to 87.30\% at 65K. The paired 95\% interval for the difference is $[-2.77,+0.81]$ points.
Both beat \singlearm{} (Table~\ref{tab:app_ci}).
On LiveCodeBench with eight samples per problem, separate and shared caches score 85.00\% and 85.07\%.
On an additional math test, BeyondAIME, they score 70.0\% and 74.0\%, respectively (Table~\ref{tab:app_open_budgets}).

\paragraph{When does looping pay off under a time limit?}
On eight H200 GPUs, 27B \looparm{} decodes at 24.06 tokens/s versus 30.67 for \singlearm{}.
We estimate accuracy at fixed wall-clock budgets by replaying 65K runs with measured decoding rates and time to first token.
At 480 seconds, \singlearm{} leads by 4.49 points.
At 1,920 seconds, \looparm{} leads with 87.00\% versus 83.97\% for \singlearm{}, exceeding the 86.04\% that \nativearm{} reaches with twice the time budget (Figure~\ref{fig:clock}, Table~\ref{tab:wallclock}).

\subsection{Two Passes Early, One Later}
\label{sec:payoff_taming}

\textbf{Turning off the gate leaves the second pass running.}
It can still read the recurrent states it built over thousands of tokens.
Instead, \bypass{} sends the first-pass output straight to the frozen Coda.
We test this by masking the second-pass output after a cutoff. A prototype that skips the computation altogether reproduces six long test traces token for token (Algorithm~\ref{alg:decoding}).

\begin{table}[!htb]
\centering
\caption{\textbf{Switching back to one pass on 9B.}
\textbf{(A)} Accuracy (\%) with matched control runs. Gains compare each switch with two passes throughout at 65K. Separate runs can differ before the switch.
\textbf{(B)} On long solutions, we report accuracy per trace and weight the 90 problems equally for gains.}
\label{tab:payoffs}
\footnotesize
\subtabtitle{(A) Open generation}{}
\begin{tabular*}{\textwidth}{@{\extracolsep{\fill}}llrrrrr@{}}
\toprule
Checkpoint & Run & 8K & 32K & 65K & Math at 65K & Gain (pp) \\
\midrule
Short windows & \singlearm{} & 33.37 & 66.38 & 72.98 & 75.00 & --- \\
 & \looparm{} throughout & 39.97 & 62.25 & 65.93 & 60.37 & ref. \\
\hlrow & Switch at 8K & 39.26 & 64.31 & \textbf{70.92} & 71.95 & $+4.99$ \\
 & Switch at 16K & 40.37 & 63.31 & 69.91 & 69.11 & $+3.98$ \\
\midrule
16K continuation & \singlearm{} & 34.68 & 68.40 & 72.63 & 74.59 & --- \\
 & \looparm{} throughout & 41.48 & 64.82 & 67.69 & 59.15 & ref. \\
\hlrow & Switch at 8K & 41.13 & 64.62 & \textbf{70.31} & 72.36 & $+2.62$ \\
 & Switch at 16K & 41.83 & 63.46 & 68.95 & 66.87 & $+1.26$ \\
\bottomrule
\end{tabular*}

\vspace{4pt}
\subtabtitle{(B) Long traces at 65K}{(short-window 9B)}
\begin{tabular*}{\textwidth}{@{\extracolsep{\fill}}lrrr@{}}
\toprule
Run & Correct traces & Accuracy (\%) & Gain per problem (pp) \\
\midrule
\looparm{} throughout & 74 / 122 & 60.66 & ref. \\
Restart from the prefix & 84 / 122 & 68.85 & --- \\
\hlrow Switch at 8K & 90 / 122 & \textbf{73.77} & $+10.56$ \\
Switch at 16K & 89 / 122 & 72.95 & $+11.48$ \\
\bottomrule
\end{tabular*}
\end{table}

At token 16,384 on 9B, switching to one pass cuts ordinary-token KL divergence from \forcedarm{} by 90.3\% over the next 16 tokens. Turning off the gate cuts it by 40.9\%.
The stopping shift fades more slowly (Table~\ref{tab:app_relax}).

\paragraph{How much of the 65K gap can we close?}
On short-window 9B, switching at 8K raises 65K accuracy from 65.93\% to \textbf{70.92\%} in the matched rerun, still 2.07 points behind \singlearm{}.
At 8K it retains a 5.90-point lead over \singlearm{} (Table~\ref{tab:payoffs}A).
On a separate set of long solutions, the switch yields 90 correct answers, up from 74 with two passes throughout (Table~\ref{tab:payoffs}B).

\paragraph{What changes with longer training windows?}
A short window rewards finishing in time. A longer one can also reward continuing a promising solution (Proposition~\ref{prop:rlvr}).
We compare the GDN write gates across passes, $\Delta\bar{\beta}_t=\E[\beta_t^{(2)}-\beta_t^{(1)}]$.
On both short-window models, the second pass writes more strongly on average.
On 27B, mixing in long windows reduces the mean shift from $3.55$ to $0.43$ in units of $10^{-3}$. On slow heads the sign reverses (Figure~\ref{fig:payoffs}c, Table~\ref{tab:app_gdn_alpha}).

On 9B after 16K continuation, switching at 8K still raises contest math accuracy by 13.21 points.
The overall gain is smaller at 2.62 points, with a 95\% interval of $[-0.25,+5.44]$ (Table~\ref{tab:app_ci}).
\FloatBarrier

%% file: sec6_discussion.tex
\begin{samepage}
\section{Discussion and Conclusion}
\label{sec:discussion}

\textbf{Training with a loop and running it at inference are separate decisions.}
A second pass helps both models under a 1K thinking cap (Table~\ref{tab:tight}).
At 65K, 27B retains its gains over \singlearm{} on math and science even when run once.
When we average eight samples per coding problem, the second pass adds an estimated 1.50 points on code but only 0.08 overall (Tables~\ref{tab:transfer} and~\ref{tab:app_ci}).
\par\end{samepage}

\paragraph{Why can studies disagree?}
Results depend on which layers we train and when we stop generation.
Training the shared middle layers helps 9B. Extending training to the readout lowers 27B accuracy (Table~\ref{tab:thresholds}).

Training can change how long a model thinks~\citep{aggarwal2025l1,hou2025thinkprune,luo2025o1pruner,zavidnyi2026budget}. The evaluation cutoff also matters.
In a 2K pilot, 4K extra answer tokens cut the two-pass lead from 6.01 to 0.79 points (Appendix~\ref{app:stopping}).
At exactly 1,024 thinking tokens, both models beat \singlearm{} by nearly five points (Table~\ref{tab:app_strata}).

\paragraph{Limitations.}
A second pass raises compute per token by about 25\%.
Our 27B replay favors \looparm{} at the two longest time budgets (Figure~\ref{fig:clock}) but neither matches FLOPs~\citep{sukthanker2026nofreeloop} nor captures changes in serving load.
Training windows differ across scales. We tested cache sharing only with three GDN layers per full attention layer.
Our confidence intervals hold checkpoints fixed. In an earlier test, the 27B gain at 65K changed sign across training seeds (Appendix~\ref{app:hygiene}).

\paragraph{How should we use the loop?}
As solutions lengthen, one- and two-pass runs of short-window 9B increasingly agree on what to write but disagree on when to stop (Figure~\ref{fig:dissociation}).
Switching to one pass at 8K recovers much of the lost accuracy (Table~\ref{tab:payoffs}).

LPT and BeNice! train with shared KV~\citep{monea2026sharedmem,prairie2026benice}.
Like Koi-4B and Looped CED~\citep{ladhak2026koi,leng2026loopedced}, we introduce sharing at inference (Table~\ref{tab:app_lit_matrix}).
When both passes run, \textbf{keep the recurrent states separate and share one attention cache.}
At equal thinking length, 9B retains 91\% of the second-pass gain without retraining or extra attention KV memory per token (Table~\ref{tab:dissociation}C).

%% file: app_a_proofs_lit.tex
\section{How the Loop Works}
\label{app:proofs}

\subsection{How the Gate Learns from a Zero Start}
\label{app:gate_spec}

\textbf{How can the gate learn if its first correction is zero?}
We initialize only the output projection and bias to zero.
The input projection starts at random, so the output projection already has a signal to learn from on the first update.

At token $t$, the frozen Prelude supplies the anchor $a_t$. Pass~1 of the Core returns $m_t^{(1)}$.
\inputgate{} uses both to choose a weight for each coordinate, matches the scale of the first-pass output to the anchor, and caps the correction before Pass~2.
\begin{align}
\tilde{n}_a &= \mathrm{RMSNorm}_{\gamma_a}(a_t), \qquad
\tilde{n}_s = \mathrm{RMSNorm}_{\gamma_s}\!\big(m_t^{(1)}\big), \label{eq:gate_norm} \\
g_t &= \tanh\!\Big(W_b\, W_a \big[\tilde{n}_a \,\|\, \tilde{n}_s\big] + b\Big) \in (-1, 1)^d, \label{eq:gate_tanh} \\
\hat{s}_t &= \tilde{n}_s \cdot \frac{\rms_\varepsilon(a_t)}{\rms_\varepsilon(\tilde{n}_s)}, \qquad
\Delta_t = g_t \odot \big(\hat{s}_t - a_t\big), \label{eq:gate_match} \\
\delta_t &= \mathrm{clip}_\eta(\Delta_t; a_t) \triangleq \Delta_t \cdot \min\!\left(1,\; \frac{\eta\,\|a_t\|_2}{\max(\|\Delta_t\|_2, \varepsilon_{\mathrm{clip}})}\right), \qquad
x_t^{(2)} = a_t + \delta_t, \label{eq:gate_clip}
\end{align}
where $\delta_t=\mathcal G_\phi(a_t,m_t^{(1)})$, $\rms_\varepsilon(u)=\sqrt{\|u\|_2^2/d+\varepsilon}$ and $\mathrm{RMSNorm}_\gamma(u)=\gamma\odot u/\rms_\varepsilon(u)$.
We use $\varepsilon=10^{-6}$, $\varepsilon_{\mathrm{clip}}=10^{-12}$ and $\eta=0.40$.
The five FP32 tensors are $\gamma_a,\gamma_s,b\in\R^d$, $W_a\in\R^{r\times 2d}$ and $W_b\in\R^{d\times r}$.
At rank $r=136$, the gate has 1.68M parameters on 9B and 2.10M on 27B.

\begin{proposition}[Zero start and bounded correction]
\label{prop:gate}
Start both passes from identical states. Set $\gamma_a=\gamma_s=\mathbf{1}$ and $W_b=b=0$, and draw the entries of $W_a$ independently from $\mathcal{N}(0,\sigma_a^2)$ with $\sigma_a>0$.
Assume $\eta\|a_t\|_2>\varepsilon_{\mathrm{clip}}$.
The initial predictions match one pass exactly. If the batch signal $B$ defined below is nonzero, the initial gradient of $W_b$ is nonzero almost surely.
At every update, $\|\delta_t\|_2\leq\eta\|a_t\|_2$.
\end{proposition}

\begin{proof}
At initialization $g_t=0$, so both passes see $a_t$ at every position. The same Core weights and initial states give the same outputs by induction over tokens. The frozen Coda therefore sees the single-pass output.

\textbf{The first update.}
Write $h_t=[\tilde n_a\,\|\,\tilde n_s]$, $d_t=\hat s_t-a_t$ and $u_t=\nabla_{x_t^{(2)}}\mathcal L$, the total gradient of the prediction loss.
At zero, clipping is inactive and $\tanh'(0)=1$. The chain rule gives
\[
 B=\sum_t(d_t\odot u_t)h_t^\top,\qquad
 \nabla_{W_b}\mathcal L=B W_a^\top,\qquad \nabla_{W_a}\mathcal L=0.
\]
For a fixed batch, $B$ is independent of the random draw of $W_a$ at initialization.
If $B\ne 0$, a Gaussian row of $W_a$ lies in its null space with probability zero.
Setting \emph{both} projections to zero would keep both matrix gradients at zero, even as the bias learns.

\textbf{The size of the correction.}
RMS matching bounds the correction even if the first-pass output grows with depth. Equation~\eqref{eq:gate_match} gives
\[
 \|\hat s_t\|_2^2=\frac{\|\tilde n_s\|_2^2}{\|\tilde n_s\|_2^2+d\varepsilon}
 (\|a_t\|_2^2+d\varepsilon),\qquad
 \|d_t\|_2\leq \|a_t\|_2+\sqrt{\|a_t\|_2^2+d\varepsilon}.
\]
Clipping then bounds $\|\delta_t\|_2$ by $\min\{R_t,\|g_t\|_\infty\|d_t\|_2\}$ with $R_t=\eta\|a_t\|_2$.
Inside the ball the Jacobian is $I$. Outside, it removes the radial component of the gradient,
\[
 \frac{\partial\delta_t}{\partial\Delta_t}
 =\frac{R_t}{\|\Delta_t\|_2}
 \left(I-\frac{\Delta_t\Delta_t^\top}{\|\Delta_t\|_2^2}\right)
 \quad\text{(rank $d-1$)}. \qedhere
\]
\end{proof}

With a constant high learning rate, 80\% of corrections reached this limit (Table~\ref{tab:thresholds}C).

\textbf{What changes at the output?}
For fixed Core and Coda histories, let $\ell$ map a Core input to logits. If both inputs lie in a region where the two maps are Lipschitz, then
\[
 \|\ell(a_t+\delta_t)-\ell(a_t)\|_2\le L_{\mathrm{coda}}L_{\mathrm{core}}\|\delta_t\|_2.
\]

\clearpage
\subsection{Why Sharing the Cache Has a Second-Order Effect}
\label{app:kvlast_proof}

\textbf{Sharing the cache changes what Pass~1 reads. That change reaches Pass~2 only through the gate.}
Within \kvfull{}, the two passes can write different keys and values.
Between \kvfull{} and \kvlast{}, the question is how much those differences change the final logits.

\begin{proposition}[One cache for two passes]
\label{prop:kvlast}
Run the same two-pass checkpoint with separate Core attention caches (\kvfull{}) or one cache that Pass~2 overwrites (\kvlast{}). Keep the recurrent states private to each pass and start them from identical states.

\textup{(i)} With the same arithmetic and a single prompt chunk processed one pass at a time, both modes give identical prefill activations and logits.

\textup{(ii)} On an identical token prefix over a fixed number of decoding steps, under the small-gate assumptions below, the keys and values of the two passes in \kvfull{} differ by $O(\grms)$. Switching to \kvlast{} changes the Pass-2 input (relative to the anchor norm) and the final logits by $O(\grms^2)$.
\end{proposition}

\textbf{Assumptions for the decode bound.}
Fix the prompt length $N$ and decode horizon $H$. Throughout prefill and decoding, assume bounded activations, anchor norms bounded away from zero, and uniformly Lipschitz local Core and Coda maps, including normalization, attention and state updates.
In both runs, assume clipping is inactive and, throughout the neighborhoods we compare,
\[
 \|g_t\|_\infty=O(\grms),\qquad
 \left\|\frac{\partial g_t}{\partial\tilde n_s}\right\|_{\mathrm{op}}=O(\grms).
\]
The second condition controls how much the gate itself changes when Pass~1 changes.
A small gate value alone does not guarantee low sensitivity.
As $\grms\to0$, constants may depend on $N$ and $H$ but are uniform in $\grms$.

\begin{proof}
\textbf{Prefill.}
Pass~1 processes all $N$ prompt tokens before Pass~2 begins.
Each pass uses its own causal keys and values for the entire prompt.
Overwriting the slots therefore changes no activations. The shared cache ends prefill with exactly the Pass-2 entries of \kvfull{}.

\textbf{Within \kvfull{}.}
By Appendix~\ref{app:gate_spec}, the two inputs differ by $\delta_t=O(\grms)$ at each position.
Starting from matching states, we apply the Lipschitz bounds successively across layers and positions. The two passes' states, keys and values stay within $O(\grms)$ over this finite horizon.

\textbf{Between runs.}
Use primes for \kvlast{}. Suppose the Pass-1 recurrent states differ by $O(\grms)$ at the start of a step. Assume the Pass-2 states, the Pass-2 cache and the Coda history differ by $O(\grms^2)$. All these differences are zero after prefill.

Pass~1 now reads the shared history. It is within $O(\grms^2)$ of the separate Pass-2 history, hence within $O(\grms)$ of the separate Pass-1 history.
The Pass-1 exit and updated recurrent states thus differ by $O(\grms)$.
The frozen Prelude gives the same $a_t$ in both runs. Subtracting the two corrections gives
\[
 \delta'_t-\delta_t =
 \underbrace{g'_t}_{O(\grms)}\odot
 \underbrace{(\hat s'_t-\hat s_t)}_{O(\grms)}
 +\underbrace{(g'_t-g_t)}_{O(\grms^2)}\odot
 \underbrace{(\hat s_t-a_t)}_{O(1)} .
\]
Low sensitivity gives the second-order gate difference.
Thus $\|x_t^{(2)\prime}-x_t^{(2)}\|_2/\|a_t\|_2=O(\grms^2)$.
Pass~2 uses its own current keys and values alongside the stored history.
Its updated states and cache, the Coda history and the logits all stay within $O(\grms^2)$, closing the induction.
\end{proof}

\textbf{How large is the shift?} On matched prefixes we measure an RMS logit difference of 0.013--0.028 (Section~\ref{sec:dissoc_law}). The bound applies only while the tokens match.

\textbf{Why does 20\% less KV buy up to 25\% more tokens?}
In single-pass KV units, \kvfull{} costs $1+x$ per token and \kvlast{} costs $1$, where $x=(T-1)\rho_{\mathrm{core}}$ and $\rho_{\mathrm{core}}$ is the Core's share of attention KV.
The saving is $x/(1+x)$. At fixed mean sequence length, let $\varepsilon_{\mathrm{GDN}}$ be the non-KV fraction of the \kvlast{} pool cost, including private GDN states.
The same pool then holds $1+x(1-\varepsilon_{\mathrm{GDN}})$ times as many tokens.
Here $T=2$ and $\rho_{\mathrm{core}}=1/4$. We measure gains of 24.5\% on 9B and 24.3\% on 27B (Table~\ref{tab:app_ledger}).

\clearpage
\subsection{Why the Stopping Shift Can Outlast the Gate}
\label{app:rlvr_proof}

\textbf{Turning off the gate makes the inputs match. The two passes can still carry different memories.}
On 9B, we set $\delta_t=0$ at token 16,384 and keep both passes running.
Over the interval 4K--8K tokens after the switch, the stopping shift is still 44.6\% of the shift with the gate on (Figure~\ref{fig:dissociation}d).
How long can a difference in recurrent state survive once the inputs agree?

\paragraph{What the recurrence tells us.}
Consider the first Core GDN layer on a fixed token sequence.
Once its short convolution buffer has flushed, both passes produce the same $\alpha_t$, $\beta_t$, $k_t$ and $v_t$.
Subtracting the updates in Eq.~\eqref{eq:gdn_recurrence} cancels the new write exactly. With $\Delta S_t=S_t^{(2)}-S_t^{(1)}$,
\[
 \Delta S_t=\alpha_t\,\Delta S_{t-1}\big(I-\beta_t k_t k_t^\top\big).
\]
The decay gate $\alpha_t$ scales the entire difference. The write gate $\beta_t$ erases part of it along the current key.
In deeper layers, different upstream states can still change the inputs, so this recurrence is an approximation there.

\paragraph{How long can a head remember?}
With decay alone, a head with geometric mean retention $\bar\alpha=\exp(\E[\ln\alpha_t])$ has estimated half-life $\tau_{1/2}(\bar\alpha)=-\ln 2/\ln\bar\alpha$ tokens.
To estimate the effect of erasure, suppose unit keys spread evenly across their 128 dimensions conditional on the previous state difference and the two gates. Then
\[
 \E[k_t k_t^\top\mid\Delta S_{t-1},\alpha_t,\beta_t]\approx I/128,\qquad
 \bar\gamma_{\mathrm{eff}}=\exp\!\Big(\E\big[\ln\alpha_t+\ln(1-\beta_t/128)\big]\Big).
\]
We apply the same half-life formula to $\bar\gamma_{\mathrm{eff}}$.
This estimates how quickly the average update attenuates an old difference. The stopping shift itself is measured separately.

\begin{center}
\small
\renewcommand{\arraystretch}{1.14}
\begin{tabular*}{\linewidth}{@{\extracolsep{\fill}}lrrr@{}}
\toprule
Core GDN heads & 9B short & 27B short & 27B mixed \\
\midrule
Slow heads ($\bar\alpha>0.9995$) & 31 / 192 & 105 / 576 & 107 / 576 \\
\midrule
\multicolumn{4}{@{}l}{\emph{Estimated half-life in tokens}}\\
Slow heads, decay alone & 4,526 & 4,259 & 3,975 \\
Slow heads, with erasure & 955 & 678 & 693 \\
\textbf{Top five by $\bar\alpha$, with erasure} & \textbf{2,263} & \textbf{2,433} & \textbf{2,539} \\
\bottomrule
\end{tabular*}
\end{center}

We rank heads by $\bar\alpha$ within each checkpoint. Group estimates use unrounded log retentions averaged over tokens and heads, equivalent to the harmonic mean of the individual half-lives (Table~\ref{tab:app_gdn_alpha}).
Even with erasure, the five heads with the highest retention have an estimated group half-life above 2,000 tokens in every checkpoint.

\paragraph{What changes with longer training windows?}
On 27B, mixing in 12K windows leaves decay times similar but reduces the mean write shift from $0.00355$ to $0.00043$.
A short window can reward stopping early. A longer one can reward continuing the same solution.

\begin{proposition}[Mixed training windows]
\label{prop:rlvr}
Let $w=\Delta\bar\beta$ be the mean Pass-2 minus Pass-1 write strength.
Let $r_s(w)$ and $r_\ell(w)$ be smooth expected verifiable rewards on short ($\leq4$K) and long (12K) windows.
With long-window fraction $\lambda$, a quadratic KL cost around $w=0$ and no length penalty, consider
\[
 J_\lambda(w)=(1-\lambda)r_s(w)+\lambda r_\ell(w)-\tfrac12\beta_{\mathrm{KL}}c\,w^2,
 \qquad \beta_{\mathrm{KL}},c>0.
\]
Assume $J_\lambda$ is strictly concave on a fixed interval $[0,w_{\max}]$ for $0\leq\lambda<1$ and the short-window optimum $w_0$ is interior.
If $r_\ell'(w_0)<r_s'(w_0)$, then every $0<\lambda<1$ gives a smaller optimal write shift $w_\lambda<w_0$.
\end{proposition}

\begin{proof}
Since $J'_0(w_0)=0$, adding long windows gives
\[
 J'_\lambda(w_0)=\lambda\big[r_\ell'(w_0)-r_s'(w_0)\big]<0.
\]
Strict concavity places the new maximum to the left of $w_0$.
\end{proof}

\clearpage
\subsection{Four Ways to Run One Checkpoint}
\label{app:algorithm}

\textbf{Two choices control decoding.} Do the passes share the Core attention cache? When do we stop running Pass~2?
The first choice sets the memory cost per token. The second sets how much computation we spend as the answer grows.

\begin{center}
\small
\renewcommand{\arraystretch}{1.23}
\begin{tabular*}{\linewidth}{@{\extracolsep{\fill}}llll@{}}
\toprule
Mode & Prompt prefill & Core KV & Passes during decoding \\
\midrule
\kvfull{} & Two passes & Separate & Two throughout \\
\kvlast{} & Two passes & Shared & Two throughout \\
\forcedarm{} & One pass & One cache & One throughout \\
\bypass{}$(K)$ & Two passes & Either & Two for the first $K$ tokens, then one \\
\bottomrule
\end{tabular*}
\end{center}

\paragraph{Prefill.}
For a prompt $e_{1:N}$, run Pass~1 over the entire prompt.
With \forcedarm{}, send that output directly to the Coda.
Otherwise, compute the gated inputs, run Pass~2 over the prompt, and send its output to the Coda.
With a shared cache, Pass~2 replaces all $N$ prompt entries (Proposition~\ref{prop:kvlast}).
The last prompt logits predict the first generated token $y_1$.

\paragraph{Counting tokens.}
In Algorithm~\ref{alg:decoding}, $t$ counts tokens already generated, excluding the prompt.
The model reads $y_t$ at position $j=N+t$ and predicts $y_{t+1}$.
Use $T_{\mathrm{cut}}=\infty$ for two passes throughout, $0$ for \forcedarm{} with one-pass prefill, and a positive integer $K$ for \bypass{}.
In this convention, an 8K cutoff uses one pass starting with the prediction of token 8,193.

\begin{algorithm}[htbp]
\caption{Predict the next token after prefill}
\label{alg:decoding}
\begin{algorithmic}[1]
\REQUIRE Generated token $y_t$, count $t\ge 1$, prompt length $N$, cutoff $T_{\mathrm{cut}}$, flag $\mathrm{share\_kv}$.
\REQUIRE Private recurrent state $S^{(p)}$ for each active pass, Core cache $\mathcal C^{(1)}$, and $\mathcal C^{(2)}$ only for two passes with separate caches.
\STATE $j\leftarrow N+t$
\STATE $a_j\leftarrow\Phi_{\mathrm{pre}}(y_t)$
\STATE $m_j^{(1)}\leftarrow\Phi_{\mathrm{core}}(a_j\,;\, S^{(1)},\mathcal C^{(1)},j)$ \hfill $\triangleright$ update state and write slot $j$
\IF{$t\ge T_{\mathrm{cut}}$}
    \STATE \textbf{return} $\Phi_{\mathrm{coda}}(m_j^{(1)})$ \hfill $\triangleright$ skip Pass~2
\ENDIF
\STATE $x_j^{(2)}\leftarrow a_j+\mathcal G_\phi(a_j,m_j^{(1)})$
\STATE $q\leftarrow 1$ \textbf{if} $\mathrm{share\_kv}$ \textbf{else} $2$
\STATE $m_j^{(2)}\leftarrow\Phi_{\mathrm{core}}(x_j^{(2)}\,;\, S^{(2)},\mathcal C^{(q)},j)$ \hfill $\triangleright$ replace slot $j$ if $q=1$
\STATE \textbf{return} $\Phi_{\mathrm{coda}}(m_j^{(2)})$
\end{algorithmic}
\end{algorithm}

\textbf{Which keys and values does each pass read?}
Each Core call updates its recurrent state (including the convolution buffer) and its designated attention cache in place.
At each attention layer it reads slots $1,\ldots,j-1$ plus the keys and values it computes for position $j$.
Under \kvlast{}, Pass~2 therefore sees the current token exactly once and overwrites the entry just written by Pass~1.
The Prelude and Coda each maintain their own history, omitted from the algorithm.

\textbf{What survives the switch?}
Setting $\delta_t=0$ (\texttt{gate\_off}) still runs Pass~2 and reads its recurrent state.
\bypass{} removes that path immediately.
The Coda retains its history in both cache modes. With shared KV, Pass~1 also keeps reading entries written by Pass~2 before the switch. With separate KV, it reads only its own entries.
This is why switching after a two-pass prefill can give different predictions from \forcedarm{}.

\textbf{Routing and compute.}
Algorithm~\ref{alg:decoding} skips Pass~2 after the cutoff. The full-suite \bypass{} evaluation used masking to select the first-pass output. On six long traces, skipping the computation in a prototype reproduced every token from the masked run.

\clearpage
\subsection{Training Loops and Sharing Memory}
\label{app:lit_matrix}

\begin{table}[htbp]
\centering
\caption{\textbf{When do passes share attention KV?}
Koi-4B and our models both train with separate caches, then share final-pass KV at inference while keeping recurrent states separate.}
\label{tab:app_lit_matrix}
\scriptsize
\setlength{\tabcolsep}{4pt}
\renewcommand{\arraystretch}{1.02}
\begin{tabularx}{\textwidth}{@{}>{\raggedright\arraybackslash}p{0.285\textwidth}>{\raggedright\arraybackslash}X@{}}
\toprule
Work & Main idea \\
\midrule
\multicolumn{2}{@{}l}{\emph{Recurrent computation and related approaches}}\\
Universal Transformer~\citep{dehghani2019universal} & Repeat a shared block, optionally with adaptive halting. \\
Giannou et al.~\citep{giannou2023looped} & Construct weights that let a looped Transformer execute programs. \\
Ouro, Parcae~\citep{zhu2025ouro,prairie2026parcae} & Pretrain language models with recurrent depth. \\
Adaptive depth~\citep{popescu2026adaptivedepth} & Study how halting gates select a state along the loop trajectory. \\
Cross-loop learning~\citep{wang2026loopopd,zhang2026elpsd,chen2026learnrecur} & Use predictions at one depth to train the model at another. \\
LT2~\citep{deng2026lt2} & Reduce attention cost with linear, sparse or hybrid attention. \\
MiMiMo~\citep{zeng2026mimimo} & Share experts across passes while keeping attention weights separate. \\
\midrule
\multicolumn{2}{@{}l}{\emph{Adapting pretrained models}}\\
Retrofitted recurrence~\citep{mcleish2025retrofitting,marchenko2026closing} & Introduce recurrence through continued training. \\
LoopUS~\citep{park2026loopus} & Recast a pretrained model as an encoder, looped block and decoder. \\
Shapiro~\citep{shapiro2026retrofitting} & Teach a 0.5B model to apply a synthetic rule one step per loop. \\
GLM-5.4~\citep{zhipu2026glm54} & Adapt a pretrained model to run 28 layers twice. \\
Looped adapters~\citep{li2026loopadapter,titus2026loopedqwen38} & Train adapters and a gate on a frozen backbone. \\
INTACT~\citep{tire2026intact} & Train an external encoder to build a latent prefix for a frozen model. \\
\midrule
\multicolumn{2}{@{}l}{\emph{Sharing KV across passes during training}}\\
LPT~\citep{monea2026sharedmem} & Pretrain later passes to read first-pass KV and a short local window. \\
BeNice!~\citep{prairie2026benice} & Fine-tune the first pass to read final-pass KV. \\
\midrule
\multicolumn{2}{@{}l}{\emph{Introducing cross-pass KV sharing at inference}}\\
Huginn~\citep{geiping2025huginn} & Cycle through a fixed number of KV cache slots per token. \\
Huang et al.~\citep{huang2026loopsdoneright} & Train at sampled depths and decode with final-pass KV. \\
Looped CED~\citep{leng2026loopedced} & Train with stochastic depth and separate KV. Decode with final-pass KV. \\
Koi-4B~\citep{ladhak2026koi} & Share final-pass KV and keep separate Gated DeltaProduct states. \\
\textbf{This work} & \textbf{Post-train 9B and 27B, then share final-pass KV with separate Gated DeltaNet states.} \\
\bottomrule
\end{tabularx}
\end{table}

%% file: app_b_to_f_audits.tex
\FloatBarrier
\section{When Do Models Stop?}
\label{app:stopping}

\textbf{Most of the early lead disappears when both models can answer.}
In an early test on 882 problems, two passes beat one by 53 correct answers at 2,048 tokens. We counted unfinished runs as wrong. Giving those runs up to 4,096 tokens to answer narrowed the gap to seven.

\textbf{When is a model ready to answer?}
Table~\ref{tab:app_overhang}A tracks when the correct answer first appears. In panel B, we insert \stoptag{} at successive paragraph breaks from that point on. We define $\tau_{\mathrm{suff}}$ as the first break that yields two independently sampled correct answers with no increase in length.

Tables~\ref{tab:app_capforced} and~\ref{tab:app_bias} use our earlier 392-problem set (AIME 2024 and 2025, MATH-500 Level~5 and GPQA-Diamond). Table~\ref{tab:app_probes} tests how the model responds to an error in its own reasoning.

\begin{table}[htbp]
\centering
\caption{\textbf{How long do base models keep thinking after finding the answer?}
On routine problems, 9B writes $21.1\times$ as many characters as 27B after the correct answer first appears.}
\label{tab:app_overhang}
\footnotesize
\begin{tabular*}{\textwidth}{@{\extracolsep{\fill}}lrrr@{}}
\toprule
\multicolumn{4}{@{}l}{\textbf{A}\quad Mean thinking characters before / after the correct answer first appears}\\
Problems & 9B \nativearm{} & 27B \nativearm{} & Share after (9B / 27B)\\
\midrule
Routine (230, both correct by 16K) & 3,221 / 17,533 & 1,072 / 832 & 84.5\% / --- \\
Hard math (62, both correct by 65K) & 24,747 / 32,812 & 7,093 / \textbf{25,624} & 66\% / \textbf{73\%} \\
AIME 2025 ($30\times4$, 65K) & --- & 14,152 / 35,972 & --- / 71.8\% \\
\end{tabular*}
\par
\begin{tabular*}{\textwidth}{@{\extracolsep{\fill}}lrrrrr@{}}
\midrule
\multicolumn{6}{@{}l}{\textbf{B}\quad 27B thinking tokens after $\tau_{\mathrm{suff}}$ (2,734 traces) and stop probability at $\tau_{\mathrm{suff}}$ (239 held-out points)}\\
9B correct (four runs) & Math & Code & Science & Held-out points & $P(\mathrm{stop})$ \\
\midrule
4/4 (easiest) & 107 & 102 & 29 & 49 & 60.7\% \\
3/4 & 103 & 135 & 29 & 32 & 7.9\% \\
2/4 & 144 & 163 & 28 & 28 & 7.7\% \\
1/4 & 239 & 335 & 64 & 35 & 11.1\% \\
0/4 (hardest) & 516 & 1,040 & 221 & 95 & 8.1\% \\
\bottomrule
\end{tabular*}
\par\vspace{1pt}\raggedright\scriptsize
On routine problems we pool characters. On hard math we average per-problem shares.
$P(\mathrm{stop})$ is the geometric mean probability of \stoptag{} after a newline. Across all held-out points, it is 0.010\% for 9B (172 points) and 12.7\% for 27B (239 points), with mean negative log-likelihoods (NLL) of 9.17 and 2.06 nats.
\end{table}

\begin{table}[htbp]
\centering
\caption{\textbf{Reserving 4K tokens to answer lifts 9B accuracy from 31.51\% to 69.20\%.}
If 9B is still thinking at the cap, we insert \stoptag{} and sample two answers from the same prefix, each with a 4K budget. The pooled score excludes code.}
\label{tab:app_capforced}
\footnotesize
\begin{tabular*}{\textwidth}{@{\extracolsep{\fill}}lrrr@{}}
\toprule
Policy & Math and GPQA (\%) & $\Delta$ (pp) & LCB (\%) \\
\midrule
\multicolumn{4}{@{}l}{\emph{12K total budget, forced stop at 8K}} \\
\nativearm{}, free generation & \textbf{31.51} & $-37.69$ & 21.14 \\
\hlrow\nativearm{}, forced stop & \textbf{69.20} & ref. & 22.86 \\
Single-pass LoRA, forced stop & 72.10 & $+2.90$ & 30.29 \\
Gate $+$ Coda LoRA ($T{=}3$), forced stop & 72.07 & $+2.87$ & 31.14 \\
\addlinespace[3pt]
\multicolumn{4}{@{}l}{\emph{36K total budget, forced stop at 32K}} \\
\nativearm{}, free generation & 79.24 & $-5.52$ & 50.86 \\
\nativearm{}, forced stop & 84.76 & ref. & 52.86 \\
\bottomrule
\end{tabular*}
\par\raggedright\scriptsize
$\Delta$ compares each policy with forced \nativearm{} on the 392 math and science problems at the same total budget.
\end{table}

\begin{table}[htbp]
\centering
\caption{\textbf{Where do the saved thinking tokens go?}
With a $+8$ bias on \stoptag{}, 42.6\% reappear in the answer. With the dynamic gate, only 0.3\% do. Both gates have 3.81M parameters. Only the dynamic gate uses the current hidden states.}
\label{tab:app_bias}
\scriptsize
\begin{tabular*}{\textwidth}{@{\extracolsep{\fill}}lrrrrrrr@{}}
\toprule
& \multicolumn{3}{c}{Accuracy change (pp)} & & \multicolumn{3}{c}{Generation at 65K} \\
\cmidrule(lr){2-4}\cmidrule(l){6-8}
9B, frozen backbone & 8K & 32K & 65K & Think $<500$ tokens & Think & Answer & Spillover \\
\midrule
\nativearm{} & 0.00 & 0.00 & 0.00 & 0.4\% & 18,808 & 938 & --- \\
Logit bias $+4$ & $+3.38$ & $+2.36$ & $+1.34$ & 1.2\% & 17,657 & 1,066 & 11.1\% \\
Logit bias $+8$ & $+10.91$ & $+2.61$ & $+0.89$ & 5.8\% & 13,758 & 3,089 & 42.6\% \\
Logit bias $+12$ & $+21.94$ & $+1.15$ & $-1.91$ & 58.5\% & 1,973 & 12,012 & 65.8\% \\
Static gate & $+4.59$ & $+2.74$ & $+1.21$ & 0.4\% & 17,236 & 941 & 0.2\% \\
\hlrows\textbf{Dynamic gate} & $+9.82$ & $+3.89$ & $+1.53$ & 0.4\% & 15,854 & 946 & \textbf{0.3\%} \\
Single-pass LoRA (3.97M) & $+17.73$ & $+4.97$ & $+1.79$ & 0.6\% & 14,081 & 1,046 & 2.3\% \\
\bottomrule
\end{tabular*}
\par\raggedright
Accuracy changes are relative to \nativearm{} on 392 problems (26.36\%, 78.32\%, 87.88\%). Lengths and early stops cover 1,743 runs, including code. Spillover is the increase in answer tokens divided by the reduction in thinking tokens, relative to \nativearm{}.
\end{table}

\begin{table}[htbp]
\centering
\caption{\textbf{What if an intermediate answer is wrong?}
On 107 problems we change one correct number, preserving wording and token count. With the dynamic gate, $P(\mathrm{stop})$ falls from 34.6\% to 20.9\%.}
\label{tab:app_probes}
\scriptsize
\begin{tabular*}{\textwidth}{@{\extracolsep{\fill}}lrrrrrrrr@{}}
\toprule
& \multicolumn{4}{c}{Stop NLL (nats)} & \multicolumn{2}{c}{Within problem} & \multicolumn{2}{c}{Edited answer} \\
\cmidrule(lr){2-5}\cmidrule(lr){6-7}\cmidrule(l){8-9}
9B, frozen backbone & $a$ & $b$ & $c$ & $d$ & $P(p_c>p_a)$ & Net shift & Original $\to$ edited & $\Delta\log p$ \\
\midrule
\nativearm{} & 11.91 & 10.96 & 9.17 & 7.21 & 65.5\% & 0.00 & 14.9\% $\to$ 3.9\% & $-0.58$ \\
Static gate & 11.77 & 10.78 & 8.86 & 6.83 & 66.1\% & $+0.17$ & --- & --- \\
\hlrows\textbf{Dynamic gate} & 8.18 & 8.28 & 5.31 & 4.19 & 68.3\% & $+1.62$ & \textbf{34.6\% $\to$ 20.9\%} & $-0.72$ \\
\quad mask Pass-1 exit $m_t^{(1)}$ & 9.94 & 9.62 & 7.51 (43\%) & 5.88 & 66.4\% & $+0.81$ & --- & --- \\
\quad mask anchor $a_t$ & 9.41 & 9.15 & 6.89 (59\%) & 5.32 & 67.0\% & $+0.98$ & --- & --- \\
Single-pass LoRA & 5.89 & 4.41 & 2.33 & 2.16 & 75.9\% & $+2.36$ & --- & $-0.70$ \\
\bottomrule
\end{tabular*}
\par\raggedright
We measure $p=P(\stoptag\mid\mathrm{newline})$ at 1,266 paragraph breaks in 198 held-out traces. Positions are before an answer ($a$, 300), insufficient ($b$, 298), first sufficient ($c$, 172) and later ($d$, 496). Parentheses give the fraction of the dynamic gate's NLL gain over \nativearm{} retained at $c$. Net shift is the change from \nativearm{} in paired $c-a$ log odds.
\end{table}

\FloatBarrier
\section{Accuracy Across Token Budgets}
\label{app:budgets}

\textbf{What does 1K buy?}
On the 455 math and science problems in Table~\ref{tab:tight}, 27B \looparm{} scores 58.41\% with 1,024 thinking tokens and up to 512 answer tokens. With 1,024 tokens for the entire response on the 496-problem set, including code, it scores 17.39\%.

\textbf{Open generation.}
We score each 65K run at every cutoff. Unfinished answers count as wrong. We weight problems equally after averaging four samples per math or science problem and using one sample per coding problem.
The six benchmarks are AIME 2025 and 2026 (30 problems each), HMMT February 2025 and 2026 (30 and 33), GPQA-Diamond (198) and LiveCodeBench-v6 (175).

\begin{table}[htbp]
\centering
\caption{\textbf{27B accuracy by total token budget.} From 2K through 16K, \looparm{} and \singlearm{} stay within one point of each other. We compute differences before rounding.}
\label{tab:app_14budget}
\footnotesize
\begin{tabular*}{\textwidth}{@{\extracolsep{\fill}}lrrrrrr@{}}
\toprule
 & \multicolumn{5}{c}{Accuracy (\%)} & Gain (pp) \\
\cmidrule(lr){2-6}\cmidrule(l){7-7}
Total tokens & \nativearm{} & \singlearm{} & \forcedarm{} & \looparm{} & \looparm{} $+$ \kvlast{} & \looparm{} $-$ \singlearm{} \\
\midrule
1,024 & 12.15 & 14.87 & 13.46 & \textbf{17.39} & 16.18 & $+2.52$ \\
2,048 & 20.87 & 29.03 & 27.57 & \textbf{29.39} & 28.23 & $+0.35$ \\
3,072 & 25.50 & \textbf{38.41} & 36.09 & 38.26 & 38.16 & $-0.15$ \\
4,096 & 29.49 & 43.50 & 42.69 & \textbf{43.95} & 43.09 & $+0.45$ \\
6,144 & 34.32 & \textbf{52.52} & 50.76 & 52.27 & 52.02 & $-0.25$ \\
8,192 & 39.26 & 58.92 & 57.46 & 59.12 & \textbf{59.17} & $+0.20$ \\
10,240 & 42.74 & 63.76 & 61.69 & \textbf{64.36} & 63.36 & $+0.60$ \\
12,288 & 46.57 & \textbf{67.89} & 64.87 & 67.59 & 67.44 & $-0.30$ \\
16,384 & 53.23 & \textbf{72.33} & 71.07 & 72.18 & \textbf{72.33} & $-0.15$ \\
20,480 & 59.32 & 74.95 & 74.55 & \textbf{76.66} & 76.41 & $+1.71$ \\
24,576 & 64.52 & 77.22 & 77.32 & 79.23 & \textbf{79.28} & $+2.02$ \\
32,768 & 70.87 & 79.74 & 81.05 & \textbf{82.26} & 81.96 & $+2.52$ \\
49,152 & 79.23 & 83.11 & 85.23 & \textbf{87.15} & 85.79 & $+4.03$ \\
\hlrow 65,536 & 86.04 & 84.07 & 86.29 & \textbf{88.26} & 87.30 & $+4.18$ \\
\midrule
65,536 (expanded) & 88.79 & 87.31 & 88.83 & \textbf{90.19} & 89.55 & $+2.88$ \\
\bottomrule
\end{tabular*}
\par\raggedright\scriptsize
The final row reports a sensitivity check on 660 problems spanning the current and earlier evaluations. The 95\% interval for the gain over \singlearm{} is $[+1.25,+4.51]$ points. The gain over \nativearm{} is $+1.40$ points $[-0.27,+3.14]$.
\end{table}

\begin{table}[htbp]
\centering
\caption{\textbf{27B accuracy by benchmark (\%).}
The last two columns are separate tests on BeyondAIME (100 problems, four samples each) and SuperGPQA-Hard (200 problems, two samples each). The overall score excludes both.}
\label{tab:app_open_budgets}
\scriptsize
\setlength{\tabcolsep}{2pt}
\begin{tabular*}{\textwidth}{@{\extracolsep{\fill}}llrrrrrrrrr@{}}
\toprule
& & \multicolumn{7}{c}{Open generation} & \multicolumn{2}{c}{Additional tests} \\
\cmidrule(lr){3-9}\cmidrule(l){10-11}
Budget & Model & AIME25 & AIME26 & HMMT25 & HMMT26 & GPQA & LCB & All & BeyondAIME & SGPQA \\
\midrule
8K & \nativearm{} & 37.50 & 38.33 & 21.67 & 22.73 & 45.96 & 38.29 & 39.26 & 13.75 & 34.00 \\
 & \singlearm{} & \textbf{64.17} & 55.83 & \textbf{44.17} & 34.85 & \textbf{73.48} & 49.14 & 58.92 & 25.75 & \textbf{47.25} \\
 & \forcedarm{} & 58.33 & 56.67 & 33.33 & 34.85 & 70.71 & 50.86 & 57.46 & 24.75 & 46.25 \\
\hlrows & \looparm{} & 62.50 & \textbf{60.83} & 39.17 & \textbf{37.12} & 70.33 & \textbf{53.14} & 59.12 & \textbf{26.75} & 44.25 \\
 & \looparm{} $+$ \kvlast{} & 60.00 & 58.33 & 40.83 & 34.85 & 71.84 & 52.57 & \textbf{59.17} & \textbf{26.75} & 44.75 \\
\addlinespace[3pt]
32K & \nativearm{} & 74.17 & 78.33 & 70.00 & 60.61 & 79.17 & 61.71 & 70.87 & 46.25 & 51.25 \\
 & \singlearm{} & 89.17 & \textbf{90.00} & 80.00 & 75.00 & 82.32 & 74.29 & 79.74 & 60.50 & \textbf{55.00} \\
 & \forcedarm{} & 87.50 & 85.00 & \textbf{84.17} & \textbf{77.27} & \textbf{86.62} & 73.14 & 81.05 & 60.25 & 54.75 \\
\hlrows & \looparm{} & \textbf{92.50} & 85.83 & 79.17 & 72.73 & 85.23 & \textbf{78.86} & \textbf{82.26} & 59.50 & \textbf{55.00} \\
 & \looparm{} $+$ \kvlast{} & 89.17 & 89.17 & 83.33 & 72.73 & 85.86 & 76.57 & 81.96 & \textbf{63.00} & 54.25 \\
\addlinespace[3pt]
65K & \nativearm{} & 92.50 & \textbf{95.00} & 90.83 & 86.36 & \textbf{87.75} & 80.57 & 86.04 & 70.50 & 55.50 \\
 & \singlearm{} & \textbf{95.83} & 93.33 & 86.67 & 86.36 & 83.21 & 80.57 & 84.07 & 68.50 & 55.00 \\
 & \forcedarm{} & 95.00 & 93.33 & 93.33 & 87.88 & 87.12 & 81.14 & 86.29 & 70.75 & 54.75 \\
\hlrows & \looparm{} & \textbf{95.83} & 92.50 & 89.17 & \textbf{88.64} & 86.49 & \textbf{88.00} & \textbf{88.26} & 70.00 & \textbf{55.75} \\
 & \looparm{} $+$ \kvlast{} & 95.00 & 93.33 & \textbf{94.17} & 84.09 & 86.62 & 85.14 & 87.30 & \textbf{74.00} & 54.75 \\
\bottomrule
\end{tabular*}
\par\raggedright\scriptsize
At 65K, \looparm{} gains 1.50 points on BeyondAIME and 0.75 on SuperGPQA-Hard over \singlearm{}. With a shared cache, the differences are $+5.50$ and $-0.25$ points.
\end{table}

\begin{table}[htbp]
\centering
\caption{\textbf{Estimated accuracy (\%) under time limits.}
We replay 65K runs using measured decode rates by sequence length and the median time to first token for each model (eight H200 GPUs, batch size eight). The 9B models use the 16K continuation.}
\label{tab:wallclock}
\scriptsize
\setlength{\tabcolsep}{3.0pt}
\begin{tabular*}{\textwidth}{@{\extracolsep{\fill}}lrrrrrrrr@{}}
\toprule
Model (measured tokens/s) & 30s & 60s & 120s & 240s & 480s & 960s & 1,920s & 3,840s \\
\midrule
27B \nativearm{} (31.57) & 11.29 & 20.21 & 28.58 & 37.90 & 51.56 & 69.71 & 84.32 & 86.04 \\
27B \singlearm{} (30.67) & \textbf{12.00} & \textbf{26.46} & \textbf{41.38} & \textbf{56.40} & \textbf{70.87} & \textbf{78.93} & 83.97 & 84.07 \\
\hlrows 27B \looparm{} (24.06) & 11.19 & 22.93 & 36.39 & 51.31 & 66.38 & 78.23 & \textbf{87.00} & \textbf{88.26} \\
27B \looparm{} $+$ \kvlast{} (24.58) & 11.44 & 22.23 & 36.95 & 50.60 & 66.18 & 78.78 & 85.48 & 87.30 \\
\midrule
9B \singlearm{} (58.82) & 3.23 & 13.00 & 30.65 & \textbf{48.08} & \textbf{65.12} & \textbf{72.43} & \textbf{72.63} & \textbf{72.63} \\
\hlrows 9B \looparm{} (46.34) & \textbf{4.94} & \textbf{17.19} & \textbf{32.46} & 46.88 & 60.38 & 66.38 & 67.69 & 67.69 \\
\bottomrule
\end{tabular*}
\end{table}

\begin{figure}[htbp]
\centering
\includegraphics[width=0.64\textwidth]{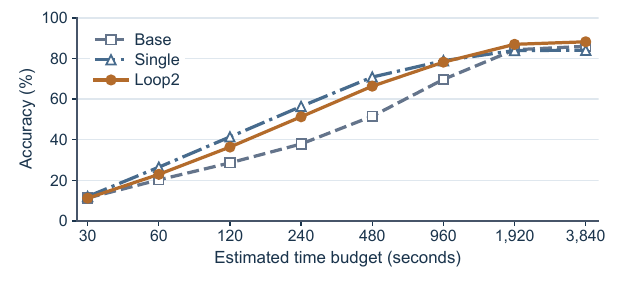}
\caption{\textbf{Estimated accuracy over time on 27B.} \singlearm{} leads through 960 seconds. At 1,920 seconds, \looparm{} reaches 87.00\%, above the 86.04\% that \nativearm{} reaches at 3,840 seconds.}
\label{fig:clock}
\end{figure}

\begin{table}[htbp]
\centering
\caption{\textbf{What does the second pass add at 65K?}
We run the same 27B weights once (\forcedarm{}) or twice (\looparm{}). Overall accuracy and mean thinking length use one sample per coding problem. The second LCB column averages eight.}
\label{tab:highlights}
\footnotesize
\begin{tabular*}{\textwidth}{@{\extracolsep{\fill}}lrrrrrr@{}}
\toprule
Variant & Overall & Math & GPQA & LCB ($k{=}1$) & LCB ($k{=}8$) & Think tokens \\
\midrule
\singlearm{} & 84.07 & 90.45 & 83.21 & 80.57 & 81.93 & 8,772 \\
\forcedarm{} & 86.29 & \textbf{92.28} & \textbf{87.12} & 81.14 & 83.50 & 9,836 \\
\hlrow\looparm{} (\kvfull{}) & \textbf{88.26} & 91.46 & 86.49 & \textbf{88.00} & 85.00 & 9,756 \\
\looparm{} $+$ \kvlast{} & 87.30 & 91.46 & 86.62 & 85.14 & \textbf{85.07} & 9,692 \\
\addlinespace[2pt]
\forcedarm{} $-$ \singlearm{} & $+2.22$ & $+1.83$ & $+3.91$ & $+0.57$ & $+1.57$ & $+1{,}064$ \\
\looparm{} $-$ \forcedarm{} & $+1.97$ & $-0.81$ & $-0.63$ & $+6.86$ & $+1.50$ & $-80$ \\
\looparm{} $-$ \singlearm{} & $+4.18$ & $+1.02$ & $+3.28$ & $+7.43$ & $+3.07$ & $+984$ \\
\bottomrule
\end{tabular*}
\end{table}

\begin{table}[htbp]
\centering
\caption{\textbf{Accuracy at 65K by response length.} Panel A groups problems by the base model's mean thinking length. The groups overlap. Panel B uses the mean length of \singlearm{} for each problem.}
\label{tab:app_pairs}
\footnotesize
\subtabtitle{(A) 27B accuracy (\%) by \nativearm{} thinking length}{\quad Gain compares \looparm{} with \singlearm{}.}
\begin{tabular*}{\textwidth}{@{\extracolsep{\fill}}lrrrrrrr@{}}
\toprule
Group & Problems & \nativearm{} & \singlearm{} & \forcedarm{} & \kvlast{} & \looparm{} & Gain (pp) \\
\midrule
$\geq$16K & 221 & 72.40 & 70.48 & 74.77 & 75.90 & 78.73 & $+8.26$ \\
$\geq$24K & 164 & 64.02 & 63.72 & 69.21 & 69.82 & 73.48 & $+9.76$ \\
$\geq$32K & 124 & 55.44 & 58.47 & 65.12 & 66.33 & 69.35 & $+10.89$ \\
\hlrow $\geq$40K & 97 & 45.36 & 52.32 & 58.25 & 60.05 & 64.95 & $\mathbf{+12.63}$ \\
LCB $\geq$32K & 61 & 52.46 & 57.38 & 62.30 & 67.21 & 75.41 & $+18.03$ \\
\bottomrule
\end{tabular*}

\vspace{3pt}
\subtabtitle{(B) Gains by \singlearm{} length (pp)}{\quad We use thinking tokens for 27B and total tokens for 9B.}
\begin{tabular*}{\textwidth}{@{\extracolsep{\fill}}llrrr@{}}
\toprule
Checkpoint & \singlearm{} length & Problems & \looparm{} $-$ \singlearm{} & \looparm{} $-$ \forcedarm{} \\
\midrule
27B, mixed horizon (496) & $\leq$16K & 397 & $+1.89$ & $+0.82$ \\
\hlrow & $>$16K & 99 & $\mathbf{+13.38}$ & $+6.57$ \\
\addlinespace[2pt]
9B, 12K window (step 20) & $\leq$16K & 363 & $+0.41$ & $+0.07$ \\
\hlrow & $>$16K & 204 & $\mathbf{-7.60}$ & $-8.33$ \\
\addlinespace[2pt]
9B, 16K continuation (step 60) & $\leq$16K & 387 & $0.00$ & --- \\
\hlrow & $>$16K & 180 & $\mathbf{-12.36}$ & --- \\
\bottomrule
\end{tabular*}
\par\raggedright\scriptsize
Both 9B evaluations use the earlier 567-problem set (the 392 problems in Table~\ref{tab:app_capforced} plus LCB). Dashes indicate unreported results.
\end{table}

\begin{table}[htbp]
\centering
\caption{\textbf{Which GPQA answers change between 8K and 65K?}
We group the paired runs by which 27B models finish by 8K. In 79 pairs only \singlearm{} finishes by 8K. Given 65K, \looparm{} solves 63 of these.}
\label{tab:app_gpqa_strata}
\footnotesize
\begin{tabular*}{\textwidth}{@{\extracolsep{\fill}}lrrrrrrr@{}}
\toprule
& & \multicolumn{3}{c}{Correct by 8K} & \multicolumn{3}{c}{Correct by 65K} \\
\cmidrule(lr){3-5}\cmidrule(l){6-8}
Finished by 8K & Pairs & \singlearm{} & \looparm{} & Net & \singlearm{} & \looparm{} & Net \\
\midrule
Both & 566 & 526 & 530 & $+4$ & 526 & 530 & $+4$ \\
\hlrow Only \singlearm{} & \textbf{79} & 56 & \textbf{0} & $-56$ & 56 & \textbf{63} & $+7$ \\
Only \looparm{} & 31 & 0 & 27 & $+27$ & 20 & 27 & $+7$ \\
Neither & 116 & 0 & 0 & 0 & 57 & 65 & $+8$ \\
\midrule
All pairs & 792 & 582 & 557 & $\mathbf{-25}$ & 659 & 685 & $\mathbf{+26}$ \\
\bottomrule
\end{tabular*}
\par\raggedright\scriptsize
Net is \looparm{} minus \singlearm{}. The overall accuracy gap moves from $-3.16$ to $+3.28$ percentage points.
On GPQA at 65K, \forcedarm{} scores 87.12\% versus 87.75\% for \nativearm{} and uses 61\% fewer thinking tokens (6,204 versus 15,978).
\end{table}

\begin{table}[htbp]
\centering
\caption{\textbf{Accuracy gain when both models use exactly the same number of thinking tokens.}
Each cell gives the \looparm{} gain in points (net correct answers / matched runs). The matched runs can change with the cap and the comparison model.}
\label{tab:app_strata}
\scriptsize
\renewcommand{\arraystretch}{1.12}
\setlength{\tabcolsep}{2.5pt}
\begin{tabular*}{\textwidth}{@{\extracolsep{\fill}}lllrrr@{}}
\toprule
& & & \multicolumn{3}{c}{Both use the full thinking cap ($E_{00}$)} \\
\cmidrule(lr){4-6}
Model & Baseline & Task & 1K & 2K & 4K \\
\midrule
27B & \singlearm{} & Math & $+2.65$ (17/641) & $+3.44$ (18/523) & $+5.50$ (21/382) \\
 &  & GPQA & $+7.17$ (37/516) & $+3.81$ (14/367) & $+0.44$ (1/228) \\
\hlrows &  & Pooled & $+4.67$ (54/1,157) & $+3.60$ (32/890) & $+3.61$ (22/610) \\
\addlinespace[2pt]
 & \forcedarm{} & Math & $+1.90$ (12/633) & $+1.53$ (8/522) & $+0.77$ (3/391) \\
 &  & GPQA & $+4.70$ (26/553) & $+2.35$ (10/426) & $+1.74$ (5/287) \\
 &  & Pooled & $+3.20$ (38/1,186) & $+1.90$ (18/948) & $+1.18$ (8/678) \\
\addlinespace[2pt]
9B & \singlearm{} & Math & $+3.70$ (34/918) & $+2.70$ (21/777) & $+1.35$ (9/666) \\
 &  & GPQA & $+6.21$ (46/741) & $-0.18$ ($-1$/559) & $-3.19$ ($-11$/345) \\
\hlrows &  & Pooled & $+4.82$ (80/1,659) & $+1.50$ (20/1,336) & $-0.20$ ($-2$/1,011) \\
\addlinespace[2pt]
 & \forcedarm{} & Math & $+6.31$ (57/903) & $+2.48$ (19/766) & $-0.46$ ($-3$/649) \\
 &  & GPQA & $+8.05$ (59/733) & $+1.65$ (9/547) & $+1.18$ (4/339) \\
 &  & Pooled & $+7.09$ (116/1,636) & $+2.13$ (28/1,313) & $+0.10$ (1/988) \\
\bottomrule
\end{tabular*}
\par\raggedright\scriptsize
We pool matched runs across 257 math and 198 GPQA problems. Each model has up to 512 additional tokens to answer. Table~\ref{tab:tight} includes runs that stop early.
\end{table}

\begin{table}[htbp]
\centering
\caption{\textbf{27B results on LiveCodeBench-v6 at 65K, one sample per problem.}
We group problems by official difficulty, platform and release date. The last column divides median thinking length for \nativearm{} by that for \looparm{}.}
\label{tab:app_lcb_split}
\scriptsize
\setlength{\tabcolsep}{2.2pt}
\renewcommand{\arraystretch}{1.16}
\begin{tabular*}{\textwidth}{@{\extracolsep{\fill}}lrrrrrrrrr@{}}
\toprule
 & \multicolumn{5}{c}{Accuracy at 65K (\%)} & \multicolumn{3}{c}{\looparm{} gain (pp)} & Median \\
\cmidrule(lr){2-6}\cmidrule(lr){7-9}
Group & \nativearm{} & \singlearm{} & \forcedarm{} & \kvlast{} & \looparm{} & vs.\ \nativearm{} & vs.\ \singlearm{} & vs.\ \forcedarm{} & ratio \\
\midrule
\multicolumn{10}{@{}l}{\emph{By official difficulty}} \\
Easy (43) & \textbf{100.00} & 97.67 & \textbf{100.00} & \textbf{100.00} & \textbf{100.00} & $+0.00$ & $+2.33$ & $+0.00$ & 1.29$\times$ \\
Medium (52) & \textbf{96.15} & 92.31 & 92.31 & 94.23 & \textbf{96.15} & $+0.00$ & $+3.85$ & $+3.85$ & 3.94$\times$ \\
\hlrows Hard (80) & 60.00 & 63.75 & 63.75 & 71.25 & \textbf{76.25} & $+16.25$ & $+12.50$ & $+12.50$ & 2.64$\times$ \\
\addlinespace[2pt]
\multicolumn{10}{@{}l}{\emph{By official platform}} \\
AtCoder (112) & 72.32 & 75.00 & 78.57 & 80.36 & \textbf{83.93} & $+11.61$ & $+8.93$ & $+5.36$ & 3.22$\times$ \\
LeetCode (63) & \textbf{95.24} & 90.48 & 85.71 & 93.65 & \textbf{95.24} & $+0.00$ & $+4.76$ & $+9.52$ & 3.94$\times$ \\
\addlinespace[2pt]
\multicolumn{10}{@{}l}{\emph{Hard problems by platform and a separate release-date check}} \\
AtCoder Hard (60) & 50.00 & 56.67 & 61.67 & 66.67 & \textbf{70.00} & $+20.00$ & $+13.33$ & $+8.33$ & 2.40$\times$ \\
LeetCode Hard (20) & 90.00 & 85.00 & 70.00 & 85.00 & \textbf{95.00} & $+5.00$ & $+10.00$ & $+25.00$ & 2.05$\times$ \\
Post-2025-02 (131) & 80.15 & 79.39 & 78.63 & 84.73 & \textbf{86.26} & $+6.11$ & $+6.87$ & $+7.63$ & 3.28$\times$ \\
\midrule
\hlrows \textbf{LCB-v6 subset (175)} & 80.57 & 80.57 & 81.14 & 85.14 & \textbf{88.00} & $+7.43$ & $+7.43$ & $+6.86$ & 2.99$\times$ \\
\bottomrule
\end{tabular*}
\par\raggedright\scriptsize
On the 150 problems where \nativearm{}, \singlearm{} and \looparm{} all finish, \looparm{} leads \singlearm{} by 6.00 points (95\% CI $[+1.33,+11.33]$).
\end{table}

\begin{table}[htbp]
\centering
\caption{\textbf{LiveCodeBench-v6 with eight samples per problem.}
We hold each 27B checkpoint fixed, average over samples within each problem and give all 175 problems equal weight.}
\label{tab:app_lcb_k8}
\footnotesize
\renewcommand{\arraystretch}{1.14}
\setlength{\tabcolsep}{2pt}
\begin{tabular*}{\textwidth}{@{\extracolsep{\fill}}lrrrrrrrrr@{}}
\toprule
& \multicolumn{4}{c}{Accuracy (\%)} & \multicolumn{5}{c}{Paired differences (pp)}\\
\cmidrule(lr){2-5}\cmidrule(l){6-10}
Budget & S & F1 & Full & Last & F1 $-$ S & Full $-$ F1 & Full $-$ S & Last $-$ S & Last $-$ Full \\
\midrule
8K & 51.64 & 50.64 & 52.14 & 51.71 & $-1.00$ & $+1.50$ & $+0.50$ & $+0.07$ & $-0.43$ \\
16K & 63.07 & 64.57 & 65.21 & 64.07 & $+1.50$ & $+0.64$ & $+2.14$ & $+1.00$ & $-1.14$ \\
32K & 74.86 & 74.64 & 76.43 & 75.50 & $-0.21$ & $+1.79$ & $+1.57$ & $+0.64$ & $-0.93$ \\
48K & 79.71 & 80.29 & 83.07 & 81.79 & $+0.57$ & $+2.79$ & $+3.36$ & $+2.07$ & $-1.29$ \\
\hlrow 65K & 81.93 & 83.50 & 85.00 & 85.07 & $\mathbf{+1.57}$ & $\mathbf{+1.50}$ & $\mathbf{+3.07}$ & $+3.14$ & $+0.07$ \\
\midrule
\multicolumn{10}{@{}l}{\emph{At 65K, grouped by mean total tokens per problem for \singlearm{} (number of problems in parentheses)}}\\
$\leq$16K (113) & 94.91 & 94.80 & 95.80 & 95.24 & $-0.11$ & $+1.00$ & $+0.89$ & $+0.33$ & $-0.55$ \\
$>$16K (62) & 58.27 & 62.90 & 65.32 & 66.53 & $+4.64$ & $+2.42$ & $+7.06$ & $+8.27$ & $+1.21$ \\
\quad $>$32K subset (27) & 39.81 & 45.37 & 50.00 & 52.31 & $+5.56$ & $+4.63$ & $+10.19$ & $+12.50$ & $+2.31$ \\
\bottomrule
\end{tabular*}
\par\raggedright\scriptsize
S, F1, Full and Last denote \singlearm{}, \forcedarm{}, \looparm{} with \kvfull{} and \looparm{} with \kvlast{}. At 65K, each cache variant beats \singlearm{} in seven of eight draws. When both runs finish, Full and Last lead \singlearm{} by 3.54 and 3.82 points. Table~\ref{tab:transfer} substitutes the eight-sample means for the coding scores in the 496-problem evaluation.
\end{table}

\begin{table}[htbp]
\centering
\caption{\textbf{Can a single-pass student benefit from a looped teacher?}
We train two single-pass 9B students for 55 steps on verified solutions to the same math prompts. The teachers run once or three times. We evaluate both students with a 32K token budget.}
\label{tab:app_distill}
\footnotesize
\setlength{\tabcolsep}{2.5pt}
\begin{tabular*}{\textwidth}{@{\extracolsep{\fill}}lrrrrrr@{}}
\toprule
& \multicolumn{3}{c}{Student accuracy (\%)} & \multicolumn{3}{c}{Mean thinking tokens} \\
\cmidrule(lr){2-4}\cmidrule(l){5-7}
Benchmark & One pass & Three passes & $\Delta$ (pp) & One pass & Three passes & $\Delta$ \\
\midrule
AIME 2025 & 54.17 & 60.00 & $+5.83$ & 21,390 & 20,234 & $-1{,}156$ \\
AIME 2026 & 61.67 & 64.17 & $+2.50$ & 22,123 & 21,107 & $-1{,}016$ \\
HMMT Feb 2025 & 44.17 & 49.17 & $+5.00$ & 24,840 & 23,875 & $-965$ \\
HMMT Feb 2026 & 44.70 & 41.67 & $-3.03$ & 24,103 & 24,283 & $+180$ \\
MATH-500 Level~5 & 88.99 & 91.04 & $+2.05$ & 8,672 & 7,934 & $-737$ \\
\hlrow All math & 70.82 & 73.05 & $+2.24$ & 15,596 & 14,868 & $-728$ \\
\midrule
GPQA-Diamond & 77.15 & 75.38 & $-1.77$ & 8,493 & 7,968 & $-525$ \\
\bottomrule
\end{tabular*}
\par\raggedright\scriptsize
The three-pass teacher writes longer solutions on average (1,517.3 vs.\ 1,369.5 tokens), yet its student uses 4.7\% fewer thinking tokens on math. The 95\% interval for the accuracy difference spans zero (Table~\ref{tab:app_ci}).
\par\smallskip
Across 1,028 math pairs, the three-pass teacher's student finishes 76.85\% of runs, up from 74.81\%. It gets 676 answers right versus 678 on the 708 pairs where both finish. Its net gain of 23 correct answers comes from 25 extra wins on pairs where only one student finishes, offset by two fewer correct answers where both finish.
\end{table}

\FloatBarrier
\section{Tool Calling Without Thinking Tokens}
\label{app:bfcl}

\textbf{Does looping help with tool calls when thinking is disabled?}
We test 800 multi-turn tasks from BFCL~\citep{patil2025bfcl}, drawing 200 each from the base, long-context, missing-function and missing-parameter categories in BFCL V3~\citep{mao2024bfclv3}.
Our SFT and RLVR data contain no tool calls.

\textbf{After RLVR, 9B \looparm{} solves 255 tasks, up from 230 with \singlearm{} and 236 with \forcedarm{}.}
Compared with \forcedarm{}, the second pass fixes 65 errors and introduces 46.
On 27B, the gain over \singlearm{} changes sign across four checkpoints and averages $-0.94$ points.

\begin{table}[htbp]
\centering
\caption{\textbf{Tool calling on the same 800 tasks.}
On 9B, the gate alone gives the highest reported accuracy. Training the Core gives the largest gains over the corresponding single-pass controls.}
\label{tab:app_bfcl}
\scriptsize
\setlength{\tabcolsep}{3pt}
\begin{tabular*}{\textwidth}{@{\extracolsep{\fill}}lrrrrr@{}}
\toprule
 & \multicolumn{3}{c}{Accuracy (\%)} & \multicolumn{2}{c}{\looparm{} gain in points [95\% CI]} \\
\cmidrule(lr){2-4}\cmidrule(l){5-6}
Training setup & \singlearm{} & \forcedarm{} & \looparm{} & vs.\ \singlearm{} & vs.\ \forcedarm{} \\
\midrule
\multicolumn{6}{@{}l}{\emph{9B}} \\
Gate only (3.81M) & 33.38 & --- & 33.62 & $+0.25$ [$-1.75$, $+2.25$] & --- \\
Gate $+$ LoRA (4--24M) & --- & --- & --- & $+1.94$ [$-0.38$, $+4.25$] & --- \\
Core (2.0B), SFT step 1,108 & 28.50 & --- & 32.12 & $\mathbf{+3.62}$ [$+0.88$, $+6.38$] & --- \\
\hlrows Core (2.0B), RLVR step 40 & 28.75 & 29.50 & 31.88 & $\mathbf{+3.12}$ [$+0.38$, $+5.88$] & $+2.38$ [$-0.25$, $+4.88$] \\
\midrule
\multicolumn{6}{@{}l}{\emph{27B}\quad \nativearm{} scores 51.25\% (410/800).} \\
SFT step 150 & 50.25 & 48.88 & 48.38 & $-1.88$ [$-4.88$, $+1.12$] & $-0.50$ [$-3.00$, $+2.00$] \\
RLVR stage 1, step 20 & 49.12 & 48.38 & 51.38 & $+2.25$ [$-1.00$, $+5.62$] & $+3.00$ [$-0.12$, $+6.38$] \\
RLVR variant, step 10 & 51.38 & 48.25 & 49.50 & $-1.88$ [$-4.88$, $+1.25$] & $+1.25$ [$-1.88$, $+4.38$] \\
12K mixed, step 20 (main) & 49.88 & 49.88 & 47.62 & $-2.25$ [$-5.25$, $+0.75$] & $-2.25$ [$-5.25$, $+0.75$] \\
\hlrows Mean (3,200 pairs) & 50.16 & 48.84 & 49.22 & $\mathbf{-0.94}$ [$-2.75$, $+0.94$] & $+0.38$ [$-1.47$, $+2.16$] \\
\bottomrule
\end{tabular*}
\par\raggedright\scriptsize
The 3.81M gate uses a frozen backbone and a 3.97M LoRA control. Gate $+$ LoRA reports the mean gain across runs.
The 1,108-step SFT run is separate from the 110-step warm start in Table~\ref{tab:app_hparams}. Giving \singlearm{} 25\% more steps (1,385) narrows the SFT gain to 2.88 points. Dashes mark unreported values. We compute differences before rounding.
\end{table}

\FloatBarrier
\section{Recurrent Memory and Stopping}
\label{app:dynamics}

\textbf{On short-window 9B, the two passes increasingly agree on ordinary tokens but diverge on when to stop.}
From the first 2K tokens to positions beyond 32K, KL falls from 0.0382 to 0.0206 nats while the stopping shift rises from $+0.045$ to $+0.266$ nats (Figure~\ref{fig:dissociation}a--b).

We replay 36 long \forcedarm{} solutions, 12 each from Math, GPQA and LiveCodeBench (LCB).
Both modes solved 12 in free generation. \textbf{On the 24 that only \forcedarm{} solved,} replacing Pass~2 GDN outputs with Pass~1 outputs cuts the shift at \stoptag{} from $+0.1167$ to $+0.0066$ nats (94.4\%, Figure~\ref{fig:dissociation}c).
Over all 36, the original shift is $+0.1852$.
At \stoptag{}, $\grms$ reaches 0.418, up from 0.26--0.29 during thinking. The relative correction $\|\delta_t\|_2/\|a_t\|_2$ is 0.286, below the 0.40 cap.

\begin{table}[htbp]
\centering
\caption{\textbf{The stopping shift persists after the gate turns off.}
At token 16,384 we set the correction to zero (\texttt{gate\_off}) or skip Pass~2 (\bypass{}). Between 4K and 8K tokens after the switch, \texttt{gate\_off} retains 44.6\% of the stopping shift and just 7.0\% of ordinary-token KL, both relative to \looparm{} in the same interval.}
\label{tab:app_relax}
\scriptsize
\begin{tabular*}{\textwidth}{@{\extracolsep{\fill}}lrrrrrr@{}}
\toprule
 & \multicolumn{3}{c}{Ordinary-token $\KL$ ($\times 10^{-3}$)} & \multicolumn{3}{c}{Stopping shift (nats)} \\
\cmidrule(lr){2-4}\cmidrule(l){5-7}
Tokens since switch & \looparm{} & \texttt{gate\_off} & \bypass{} & \looparm{} & \texttt{gate\_off} & \bypass{} \\
\midrule
0--16 & 21.25 & 12.55 & \textbf{2.06} & $+0.1690$ & $+0.2272$ & $+0.2157$ \\
16--64 & 18.59 & 7.35 & 1.05 & $+0.1615$ & $+0.1868$ & $+0.1823$ \\
64--256 & 25.98 & 8.10 & 1.19 & $+0.1838$ & $+0.2148$ & $+0.1546$ \\
\hlrows 256--1,024 & 23.45 & 4.80 & 0.83 & $+0.1877$ & $\mathbf{+0.1989}$ & $\mathbf{+0.1257}$ \\
1K--4K & 23.03 & 2.79 & 0.60 & $+0.1790$ & $+0.1395$ & $+0.0977$ \\
16K and later & 20.57 & 0.67 & 0.27 & $+0.2664$ & $+0.0191$ & $+0.0069$ \\
\bottomrule
\end{tabular*}

\par\raggedright\scriptsize
All shifts and KL values use \forcedarm{} as the reference. Of 36 traces, 26 reach the switch and 10 exceed 32K tokens.
From 8K to 16K tokens after the switch, \texttt{gate\_off} retains 27.0\% of the shift and 5.4\% of KL. \bypass{} retains 1.5\% of KL (Figure~\ref{fig:dissociation}d).
\end{table}

\textbf{Skipping Pass~2 in free generation.}
On 122 long 9B traces at 65K (step~40), \bypass{}@8K wins 22 and loses six against uncut \looparm{}, with a 12.75-point gain on Math. It wins 20 and loses 14 against restarting from the prefix (Table~\ref{tab:payoffs}).
Switching at 16K lifts LCB from 10 to 19 correct out of 28.

\FloatBarrier
\textbf{At 27B, the stopping shift reverses on matched traces.}
We replay 30 of the 60 traces in Table~\ref{tab:app_27b_mainline_dissoc} with both checkpoints. Across all 620,610 thinking tokens, Pass~2 favors stopping with short training windows ($+0.099$ nats) and continued thinking with mixed windows ($-0.051$).

\begin{table}[htbp]
\centering
\caption{\textbf{Mixed-horizon 27B on 60 traces} (33 GPQA and 27 LCB).
At the actual stop, $p_{\mathrm{F1}}(\stoptag{})>0.998$.
Over the preceding 64 tokens, replacing Pass~2 GDN outputs moves the shift from $-0.1070$ to $+0.0048$ nats. Crossing zero explains the 104.5\% in Figure~\ref{fig:dissociation}c.}
\label{tab:app_27b_mainline_dissoc}
\scriptsize
\setlength{\tabcolsep}{2.6pt}
\begin{tabular*}{\textwidth}{@{\extracolsep{\fill}}lrrrrrrrrr@{}}
\toprule
 & & \multicolumn{3}{c}{Ordinary-token KL} & \multicolumn{3}{c}{Stopping shift (nats)} & \multicolumn{2}{c}{Removed (\%), GDN / FA} \\
\cmidrule(lr){3-5}\cmidrule(lr){6-8}\cmidrule(l){9-10}
Position & Traces / tokens & \looparm{} & GDN & FA & \looparm{} & GDN & FA & Signed & Aligned \\
\midrule
0--2K & 60 / 122.9K & 0.0103 & 0.0084 & 0.0078 & $-0.0079$ & $+0.1494$ & $-0.0306$ & --- & 47.7 / 27.5 \\
2--4K & 60 / 122.2K & 0.0059 & 0.0062 & 0.0039 & $-0.0513$ & $+0.0448$ & $-0.0888$ & 187.2 / $-73.1$ & 46.1 / 35.8 \\
4--8K & 59 / 240.0K & 0.0051 & 0.0056 & 0.0034 & $-0.0580$ & $+0.0027$ & $-0.0886$ & 104.6 / $-52.6$ & 39.8 / 36.3 \\
8--16K & 58 / 383.8K & 0.0046 & 0.0051 & 0.0030 & $-0.0775$ & $-0.0397$ & $-0.0752$ & 48.8 / 2.9 & 43.6 / 44.8 \\
16--32K & 35 / 330.9K & 0.0042 & 0.0047 & 0.0028 & $-0.0899$ & $-0.1251$ & $-0.1019$ & $-39.1$ / $-13.3$ & 43.9 / 47.0 \\
32K+ & 10 / 74.3K & \textbf{0.0039} & 0.0039 & 0.0027 & $\mathbf{-0.1688}$ & $-0.1258$ & $-0.1706$ & 25.5 / $-1.0$ & 62.6 / 42.4 \\
\midrule
\hlrows\textbf{Pre-64} & 60 / 3,840 & 0.0086 & 0.0098 & 0.0061 & $\mathbf{-0.1070}$ & $\mathbf{+0.0048}$ & $-0.0922$ & \textbf{104.5} / 13.8 & 40.0 / 29.0 \\
Pre-256 & 60 / 15,360 & 0.0063 & 0.0069 & 0.0045 & $-0.0929$ & $-0.0115$ & $-0.0621$ & 87.6 / 33.1 & 40.3 / 38.6 \\
All thinking & 60 / 1.23M & 0.0053 & 0.0055 & 0.0036 & $-0.0596$ & $-0.0255$ & $-0.0759$ & 57.3 / $-27.4$ & 44.7 / 41.7 \\
Answer & 60 / 42.9K & 0.0029 & 0.0038 & 0.0019 & $-0.4634$ & $-0.2366$ & $-0.4133$ & 48.9 / 10.8 & 50.8 / 28.3 \\
\bottomrule
\end{tabular*}
\par\raggedright\scriptsize
GDN and FA name the outputs replaced with their Pass~1 counterparts. Pre-64 and Pre-256 end just before \stoptag{}.
For token shifts $d_t$ before and $r_t$ after replacement, signed removal is $\sum_t(d_t-r_t)/\sum_t d_t$ (omitted near zero).
Aligned removal is $\sum_t\mathrm{sign}(d_t)(d_t-r_t)/\sum_t |d_t|$.
On GPQA, the shift over all thinking tokens is $+0.016$ nats, $+0.092$ after the GDN swap and $-0.058$ after the FA swap. On LCB beyond 32K it reaches $-0.239$ before either swap.
\end{table}

\begin{table}[htbp]
\centering
\caption{\textbf{The write shift changes sign on slow heads.}
At 27B, the mean write shift, $\Delta\bar\beta_t=\E[\beta_t^{(2)}-\beta_t^{(1)}]$, is about one eighth as large with mixed windows as with short windows.
On slow heads it goes from $+2.56$ to $-0.60$ in units of $10^{-3}$.}
\label{tab:app_gdn_alpha}
\scriptsize
\setlength{\tabcolsep}{2.5pt}
\begin{tabular*}{\textwidth}{@{\extracolsep{\fill}}lrrrrrrr@{}}
\toprule
 & & \multicolumn{2}{c}{Pass~2 decay $\alpha_t$ ($\tau_{1/2}$, tokens)} & \multicolumn{2}{c}{Slow heads ($\bar{\alpha}>0.9995$)} & \multicolumn{2}{c}{Write shift ($\times 10^{-3}$)} \\
\cmidrule(lr){3-4}\cmidrule(lr){5-6}\cmidrule(l){7-8}
Checkpoint & Heads & p50 & p90 & Count, $\bar{\alpha}$ & $\tau_{1/2}$ & All (positive layers) & Slow \\
\midrule
9B short window & 192 & 0.9926 (94) & 0.999938 (11.1K) & 31, 0.999847 & \textbf{4,526} & $+4.05$ (6/6) & $+2.35$ \\
27B short-window control & 576 & 0.9930 (98) & 0.999954 (15.0K) & 105, 0.999837 & \textbf{4,259} & $+3.55$ (10/12) & $+2.56$ \\
\hlrows\textbf{27B mixed horizon} & 576 & 0.9925 (92) & 0.999952 (14.4K) & 107, 0.999826 & \textbf{3,975} & $\mathbf{+0.43}$ (7/12) & $\mathbf{-0.60}$ \\
\bottomrule
\end{tabular*}
\par\raggedright\scriptsize
Percentiles pool token--head pairs. Half-lives use decay alone and unrounded $\alpha$, with geometric means for slow heads (Appendix~\ref{app:rlvr_proof}).
The rows cover 36, 30 and 60 traces (949K, 643K and 1.27M tokens). The Core spans layers 12--19 on 9B and 24--39 on 27B.
Of all attention projections, \texttt{linear\_attn.in\_proj\_b} shows the largest relative weight difference between \looparm{} and \singlearm{} at both scales.
\end{table}

\begin{table}[htbp]
\centering
\caption{\textbf{How much of the second-pass gain survives on 9B?}
We use the earlier 392-problem set from Table~\ref{tab:app_capforced}. Panel A matches each variant to \forcedarm{} separately. Panel B requires all six to use exactly 1,024 thinking tokens.}
\label{tab:app_9b_decouple}
\scriptsize
\setlength{\tabcolsep}{3pt}
\subtabtitle{(A) All 1,568 runs per variant}{\quad Four samples per problem. Closed means thinking ended naturally.}
\begin{tabular*}{\textwidth}{@{\extracolsep{\fill}}lrrrrrrrr@{}}
\toprule
Variant & AIME24 & AIME25 & MATH-L5 & All (\%) & Closed (\%) & Pairwise $E_{00}$ (pp) & $N$ & Net wins \\
\midrule
\forcedarm{} & 4.17 & 5.00 & 45.52 & 41.77 & 5.36 & ref. & --- & --- \\
\hlrows\looparm{} (\kvfull{}) & \textbf{16.67} & \textbf{11.67} & \textbf{57.28} & \textbf{49.94} & 8.80 & $+8.54$ & 1,381 & $+118$ \\
\looparm{} $+$ \kvlast{} & 12.50 & 10.00 & 54.10 & 49.11 & 9.50 & $+7.59$ & 1,371 & $+104$ \\
\texttt{reuse\_fa@0} (GDN kept) & 10.00 & 8.33 & 55.04 & 48.09 & 7.72 & $+5.67$ & 1,394 & $+79$ \\
\texttt{Pass1-read-FA2} & 9.17 & 7.50 & 48.88 & 44.64 & 5.04 & $+3.51$ & 1,425 & $+50$ \\
\texttt{reuse\_gdn@0} (FA kept) & 6.67 & 8.33 & 49.25 & 43.69 & 4.53 & $+1.60$ & 1,439 & $+23$ \\
\bottomrule
\end{tabular*}

\vspace{3pt}
\subtabtitle{(B) Same 1,246 runs for all six variants}{\quad Shares use the \looparm{} gain on these 358 problems.}
\begin{tabular*}{\textwidth}{@{\extracolsep{\fill}}lrrrrr@{}}
\toprule
Variant & Accuracy (\%) & Gain over \forcedarm{} (pp) & 95\% CI & Net wins & Share \\
\midrule
\forcedarm{} & 33.55 & ref. & --- & --- & --- \\
\looparm{} (\kvfull{}) & \textbf{41.65} & $\mathbf{+8.11}$ & [$+5.38$, $+10.88$] & $+101$ & 100.0\% \\
\looparm{} $+$ \kvlast{} & 40.93 & $+7.38$ & [$+4.84$, $+9.86$] & $+92$ & 91.1\% \\
\hlrows\texttt{reuse\_fa@0} (GDN kept) & 39.17 & $+5.62$ & [$+3.22$, $+8.06$] & $+70$ & \textbf{69.3\%} \\
\texttt{Pass1-read-FA2} & 37.00 & $+3.45$ & [$+1.52$, $+5.40$] & $+43$ & 42.6\% \\
\texttt{reuse\_gdn@0} (FA kept) & 35.07 & $+1.52$ & [$-0.32$, $+3.39$] & $+19$ & \textbf{18.8\%} \\
\bottomrule
\end{tabular*}
\par\raggedright\scriptsize
On pairwise $E_{00}$, \texttt{reuse\_fa@0} beats \texttt{reuse\_gdn@0} by 4.60 points ($N=1{,}412$), and \texttt{Pass1-read-FA2} trails \kvlast{} by 4.36 ($N=1{,}376$). Each comparison uses its own set of matched runs.
\end{table}

\FloatBarrier
\section{Evaluation, Serving, and Training Details}
\label{app:hygiene}

\textbf{Uncertainty.}
Table~\ref{tab:app_ci} reports paired 95\% bootstrap intervals at fixed checkpoints. For the open-generation curves, we draw whole problems within each task, keeping all samples and using the same draw at every budget. We report pointwise intervals from 10,000 draws. Equal-length gains in Table~\ref{tab:app_strata} are point estimates on matched runs.

\textbf{Training seeds.}
On the earlier 567-problem set, the 27B gain over \singlearm{} at 65K was $+3.13$ points for one training seed and $-1.81$ for another. Their mean was $+0.66$ points (paired 95\% interval over problems $[-0.64,+1.92]$). Repeated sampling from one checkpoint measures a different source of variation.

\textbf{Matched controls.}
We rerun \looparm{} for the 9B interventions. At 65K, short-window 9B scores 64.72\% in Table~\ref{tab:open_9b} and 65.93\% in the matched rerun in Table~\ref{tab:payoffs}. The 8K switch raises the latter to 70.92\%.

\begin{table}[htbp]
\centering
\caption{\textbf{Paired 95\% confidence intervals.} Differences are in percentage points unless marked in tokens. Both \kvfull{} and \kvlast{} run \looparm{}.}
\label{tab:app_ci}
\footnotesize
\setlength{\tabcolsep}{3pt}
\subtabtitle{(A) Main comparisons}{\quad Open generation uses a 65K budget unless otherwise specified.}
\begin{tabular*}{\textwidth}{@{\extracolsep{\fill}}llrr@{}}
\toprule
Evaluation & Comparison & Difference & 95\% CI \\
\midrule
9B, 1K cap (Table~\ref{tab:tight}) & \looparm{} $-$ \singlearm{} & $+4.67$ & $[+2.69, +6.65]$ \\
 & \looparm{} $-$ \forcedarm{} & $+7.14$ & $[+5.16, +9.12]$ \\
27B, 1K cap (Table~\ref{tab:tight}) & \looparm{} $-$ \singlearm{} & $+3.46$ & $[+1.76, +5.22]$ \\
 & \looparm{} $-$ \forcedarm{} & $+2.64$ & $[+1.10, +4.23]$ \\
\addlinespace[3pt]
\hlrow 27B, 65K (Table~\ref{tab:open}) & \kvfull{} $-$ \singlearm{} & $\mathbf{+4.18}$ & $[+2.07, +6.40]$ \\
 & \forcedarm{} $-$ \singlearm{} & $+2.22$ & $[+0.20, +4.23]$ \\
 & \kvfull{} $-$ \forcedarm{} & $+1.97$ & $[-0.05, +4.03]$ \\
 & \kvlast{} $-$ \singlearm{} & $+3.23$ & $[+1.31, +5.24]$ \\
 & \kvlast{} $-$ \kvfull{} & $-0.96$ & $[-2.77, +0.81]$ \\
 & \kvfull{} $-$ \nativearm{} & $\mathbf{+2.22}$ & $[+0.10, +4.39]$ \\
 & \kvlast{} $-$ \nativearm{} & $+1.26$ & $[-0.91, +3.48]$ \\
\addlinespace[3pt]
27B, BeyondAIME (Table~\ref{tab:app_open_budgets}) & \kvfull{} $-$ \singlearm{} & $+1.50$ & $[-3.00, +6.25]$ \\
 & \kvlast{} $-$ \singlearm{} & $+5.50$ & $[+1.00, +10.25]$ \\
27B, SuperGPQA-Hard (Table~\ref{tab:app_open_budgets}) & \kvfull{} $-$ \singlearm{} & $+0.75$ & $[-2.00, +3.50]$ \\
 & \kvlast{} $-$ \singlearm{} & $-0.25$ & $[-3.50, +2.75]$ \\
27B, LCB, $k{=}8$ (Table~\ref{tab:app_lcb_k8}) & \kvfull{} $-$ \singlearm{} & $+3.07$ & $[+1.14, +5.21]$ \\
 & \kvfull{} $-$ \forcedarm{} & $+1.50$ & $[-0.29, +3.29]$ \\
 & \kvlast{} $-$ \singlearm{} & $+3.14$ & $[+1.07, +5.36]$ \\
 & \kvlast{} $-$ \kvfull{} & $+0.07$ & $[-1.43, +1.57]$ \\
\addlinespace[3pt]
9B students, math (Table~\ref{tab:app_distill}) & Three-pass vs.\ one-pass teacher & $+2.24$ & $[-0.19, +4.77]$ \\
 & Thinking length (tokens) & $-728$ & $[-1{,}133, -323]$ \\
BFCL-800 (Table~\ref{tab:app_bfcl}) & 9B after RLVR, \looparm{} $-$ \singlearm{} & $+3.12$ & $[+0.38, +5.88]$ \\
 & 27B, four checkpoints, \looparm{} $-$ \singlearm{} & $-0.94$ & $[-2.75, +0.94]$ \\
\bottomrule
\end{tabular*}

\vspace{5pt}
\subtabtitle{(B) 65K gains by \singlearm{} length}{\quad \looparm{} $-$ \singlearm{} (Tables~\ref{tab:app_pairs}B and~\ref{tab:app_lcb_k8})}
\begin{tabular*}{\textwidth}{@{\extracolsep{\fill}}lrrrrrr@{}}
\toprule
 & \multicolumn{3}{c}{At most 16K tokens} & \multicolumn{3}{c}{More than 16K tokens} \\
\cmidrule(lr){2-4}\cmidrule(l){5-7}
Checkpoint & Problems & Gain & 95\% CI & Problems & Gain & 95\% CI \\
\midrule
27B, mixed horizon (496) & 397 & $+1.89$ & $[+0.19,+3.65]$ & 99 & $\mathbf{+13.38}$ & $[+5.56,+21.72]$ \\
27B, LCB only, $k{=}8$ & 113 & $+0.89$ & $[-0.66,+2.54]$ & 62 & $+7.06$ & $[+2.22,+12.10]$ \\
9B, 12K window & 363 & $+0.41$ & $[-1.10,+1.93]$ & 204 & $-7.60$ & $[-13.36,-1.84]$ \\
9B, 16K continuation & 387 & $0.00$ & $[-1.55,+1.49]$ & 180 & $\mathbf{-12.36}$ & $[-18.33,-6.25]$ \\
\bottomrule
\end{tabular*}
\par\raggedright\footnotesize
We use mean thinking length for 27B on all 496 problems and mean total length for LCB alone and for both 9B runs.

\vspace{5pt}
\subtabtitle{(C) 9B interventions}{\quad Output swaps at 1K and switching to one pass at 8K during 65K generation}
\begin{tabular*}{\textwidth}{@{\extracolsep{\fill}}llrr@{}}
\toprule
Evaluation & Comparison & Difference & 95\% CI \\
\midrule
1K, pairwise $E_{00}$ (Table~\ref{tab:app_9b_decouple}) & \texttt{reuse\_fa@0} $-$ \texttt{reuse\_gdn@0} & $+4.60$ & $[+2.47, +6.76]$ \\
 & \texttt{Pass1-read-FA2} $-$ \kvlast{} & $-4.36$ & $[-6.60, -2.21]$ \\
\addlinespace[3pt]
\hlrow 65K, step 40 (Table~\ref{tab:payoffs}) & \bypass{}@8K $-$ \looparm{}, 496 problems & $\mathbf{+4.99}$ & $[+2.47, +7.56]$ \\
65K, step 40 (Contest Math 123) & \bypass{}@8K $-$ \looparm{}, 123 problems & $\mathbf{+11.59}$ & $[+7.72, +15.45]$ \\
65K, step 40 (Table~\ref{tab:payoffs}) & \bypass{}@8K $-$ \looparm{}, 122 long traces & $+10.56$ & $[+2.78, +18.33]$ \\
65K, step 60 (Table~\ref{tab:payoffs}) & \bypass{}@8K $-$ \looparm{}, 496 problems & $+2.62$ & $[-0.25, +5.44]$ \\
65K, step 60 (Contest Math 123) & \bypass{}@8K $-$ \looparm{}, 123 problems & $\mathbf{+13.21}$ & $[+8.54, +17.89]$ \\
\bottomrule
\end{tabular*}
\par\raggedright\footnotesize
The 1K comparisons use 1,412 and 1,376 pairs, respectively. The 122 long traces cover 90 problems. Weighting each problem equally gives a 10.56-point gain. Weighting each trace equally gives 13.11 points (90/122 vs.\ 74/122).
\end{table}

\FloatBarrier
\textbf{Numerical precision.}
We run \inputgate{} in FP32. The trained 27B variants use FP32 GDN coefficients in Tables~\ref{tab:open} and~\ref{tab:highlights}. The \nativearm{} scores come from an earlier evaluation.
\textbf{Sharing cuts attention KV memory per token by 20\%.}
With \kvlast{}, the same pool holds 24.5\% more tokens on 9B and 24.3\% more on 27B than with \kvfull{}. GDN states stay separate.

\begin{table}[htbp]
\centering
\caption{\textbf{Attention cache capacity in vLLM.}
Each full-attention (FA) slot uses 4,096 bytes per token in BF16.
The pool can hold an estimated $\min(32,\lfloor\text{max tokens}/65{,}536\rfloor)$ concurrent 65K requests.}
\label{tab:app_ledger}
\footnotesize
\setlength{\tabcolsep}{2pt}
\begin{tabular*}{\textwidth}{@{\extracolsep{\fill}}llrrrrrrr@{}}
\toprule
 & & \multicolumn{2}{c}{FA cache} & GDN & \multicolumn{2}{c}{Cache pool} & Est.\ 65K & Mean FA KV (MiB) \\
\cmidrule(lr){3-4}\cmidrule(lr){6-7}
Model & Mode & Slots & Bytes/token & states & GiB & Max tokens & requests & All / GPQA \\
\midrule
9B & \nativearm{} & 8 & 32,768 & 24 & 85.79 & 2,726,411 & 32 & 729.8 / --- \\
 & \singlearm{} & 8 & 32,768 & 24 & 85.79 & 2,726,411 & 32 & 514.2 / 307.6 \\
 & \looparm{} (\kvfull{}) & 10 & 40,960 & 30 & 78.12 & 1,897,423 & 28 & 578.9 / 319.9 \\
\hlrow & \looparm{} $+$ \kvlast{} & \textbf{8} & \textbf{32,768} & 30 & 78.12 & \textbf{2,362,120} & \textbf{32} & \textbf{463.1} / \textbf{255.9} \\
\addlinespace[4pt]
27B & \nativearm{} & 16 & 65,536 & 48 & 55.68 & 769,335 & 11 & 1,219.2 / 998.6 \\
 & \singlearm{} & 16 & 65,536 & 48 & 55.68 & 769,335 & 11 & 548.2 / 323.7 \\
 & \looparm{} (\kvfull{}) & 20 & 81,920 & 60 & 45.91 & 402,985 & 6 & 762.2 / 525.9 \\
\hlrow & \looparm{} $+$ \kvlast{} & \textbf{16} & \textbf{65,536} & 60 & 45.91 & \textbf{500,824} & \textbf{7} & \textbf{605.8} / \textbf{401.0} \\
\bottomrule
\end{tabular*}
\par\raggedright\footnotesize
Mean FA KV covers thinking tokens at 65K, excluding prompts, final answers and GDN states. For 9B with \kvlast{}, we estimate memory at the same lengths as \kvfull{}. A dash marks an unreported value.
\end{table}

\textbf{Serving setup.}
We run vLLM in eager mode on eight NVIDIA H200 GPUs with a maximum length of 131,072 and GPU memory utilization set to 0.85 (9B) or 0.90 (27B).
Startup profiling yields different pool sizes for one and two passes. We observe no cache preemptions in 40 runs.

\textbf{Training.}
\singlearm{} and \looparm{} share the same backbone training settings and data order.
Each RLVR update uses 64 prompts with eight rollouts each (512 trajectories) and no length penalty.

\begin{table}[htbp]
\centering
\caption{\textbf{Training settings for the main checkpoints.}
Each block contains three GDN layers and one FA layer. A single-pass teacher supplies the SFT solutions.
We freeze the Prelude and Coda.}
\label{tab:app_hparams}
\footnotesize
\setlength{\tabcolsep}{4pt}
\renewcommand{\arraystretch}{1.16}
\begin{tabularx}{\textwidth}{@{}>{\raggedright\arraybackslash}p{0.22\textwidth}>{\raggedright\arraybackslash}X>{\raggedright\arraybackslash}X@{}}
\toprule
Setting & \texttt{Qwen3.5-9B} & \texttt{Qwen3.8-27B} \\
\midrule
\multicolumn{3}{@{}l}{\textbf{Backbone and warm start}} \\
Frozen layers & 0--11 and 20--31 & 0--23 and 40--63 \\
Trainable Core & Layers 12--19 (8 layers, 2.0B) & Layers 24--39 (16 layers, 6.1B) \\
SFT updates & 110 & 150 \\
Core LR (AdamW) & $10^{-6}$, BF16 weights and gradients & $10^{-6}$ \\
\midrule
\multicolumn{3}{@{}l}{\textbf{RLVR prompts and budgets}} \\
Prompt selection & 1--7 successes in eight base-model attempts & At least one success in 16 attempts \\
RLVR updates & 40, then 20 with longer windows & 20 (39 math, 10 science and 15 coding prompts per update) \\
Rollout budgets & 1K, 2K or 4K in steps 1--40, then 2K, 4K or 16K in steps 41--60 & 51 prompts at 1K, 2K or 4K and 13 with free generation up to 12K \\
\midrule
\multicolumn{3}{@{}l}{\textbf{\inputgate{} for \looparm{} only}\quad (FP32, rank 136, relative correction capped at 0.40)} \\
Gate parameters & 1.68M & 2.10M \\
Initial gate LR & $1.5\times10^{-3}$ for steps 1--10 & $3\times10^{-4}$ to $1.5\times10^{-3}$ by step 5 \\
\hlrow Reduced gate LR & $10^{-4}$ from step 11 & $10^{-4}$ from step 9 \\
Gate RMS ($\grms$) & 0.0809 (step 40), 0.0812 (step 60) & 0.0436 (SFT), 0.0846 (step 20) \\
\bottomrule
\end{tabularx}
\end{table}

\textbf{Gate learning rate.}
On 9B we lower it after 10 updates. On 27B, $\grms$ first exceeds 0.075 at update 8, so we lower the rate at update 9. Neither run clips corrections.

\textbf{Separate ablations.}
The 9B direct-answer test uses 46--49 integer-answer problems per variant and a separate 765-step SFT checkpoint for the trained Core (Table~\ref{tab:thresholds}). The depth comparison uses a separate 9B run with $\grms=0.0861$ at step 40. The 27B readout ablation trains layers 24--47 but loops only 24--39.